\documentclass{article}
\usepackage[a4paper,margin=2.5cm]{geometry}
\usepackage[T1]{fontenc}
\usepackage[utf8]{inputenc}
\usepackage{graphicx} %
\usepackage{booktabs}
\usepackage{array}
\usepackage{float} %
\usepackage{lineno} %
\usepackage{tikz}
\usetikzlibrary{arrows.meta}
\usepackage[super,comma,sort&compress]{natbib} %
\usepackage[hidelinks]{hyperref}
\title{Artificial intelligence assistant versus manual search of national and local clinical guidelines by doctors (Clinical Arena): randomised crossover study}
\author{\parbox{0.92\textwidth}{\centering Samuel~Thio\textsuperscript{1,2}, David~Tang\textsuperscript{1}, Gordon~Forbes\textsuperscript{1}, James~Roberts\textsuperscript{3}, Joseph~Mayhew\textsuperscript{4}, Armaan~Wallia\textsuperscript{5}, Titus~Murphy\textsuperscript{6}, Justin~Healy\textsuperscript{7}, Saif~Latifi\textsuperscript{2,8}, Daniel~Stahl\textsuperscript{1}, Thomas~Searle\textsuperscript{1,9,10}, James~T~H~Teo\textsuperscript{1,11,12,13}, Yali~Du\textsuperscript{14}, Richard~Dobson\textsuperscript{1,9,10,15}}}
\date{}

\begin{document}

\maketitle
\vspace{-2.5em}
\begin{flushleft}
\footnotesize
\textsuperscript{1}\textit{Department of Biostatistics and Health Informatics, Institute of Psychiatry, Psychology and Neuroscience, King's College London, London, UK}\\
\textsuperscript{2}\textit{EPSRC Centre for Doctoral Training in Data-Driven Health (DRIVE-Health), King's College London, London, UK}\\
\textsuperscript{3}\textit{Health Informatics Group, Royal College of General Practitioners, London, UK}\\
\textsuperscript{4}\textit{Clinical Effectiveness South East London (CESEL), NHS South East London Integrated Care Board, London, UK}\\
\textsuperscript{5}\textit{Manchester University NHS Foundation Trust (North Manchester General Hospital), Manchester, UK}\\
\textsuperscript{6}\textit{Old Dairy Health Centre, London, UK}\\
\textsuperscript{7}\textit{University College London Hospitals NHS Foundation Trust, London, UK}\\
\textsuperscript{8}\textit{Applied AI in Health Group, Department of Primary Care and Data Science, Faculty of Life Sciences and Medicine, King's College London, London, UK}\\
\textsuperscript{9}\textit{CogStack Limited, London, UK}\\
\textsuperscript{10}\textit{Institute of Health Informatics, University College London, London, UK}\\
\textsuperscript{11}\textit{King's College Hospital NHS Foundation Trust, London, UK}\\
\textsuperscript{12}\textit{Cleveland Clinic London, London, UK}\\
\textsuperscript{13}\textit{NIHR London Applied Research Collaboration, London, UK}\\
\textsuperscript{14}\textit{Department of Informatics, King's College London, London, UK}\\
\textsuperscript{15}\textit{NIHR Maudsley Biomedical Research Centre, South London and Maudsley NHS Foundation Trust and King's College London, London, UK}

\medskip
Correspondence to: S Thio, \href{mailto:samuel.j.thio@kcl.ac.uk}{samuel.j.thio@kcl.ac.uk}
\end{flushleft}

\section*{Abstract}

\paragraph*{Objective}

To evaluate the effect of an artificial intelligence (AI) assistant that retrieves national and local guidelines, compared with manual search of the same guidelines, on the speed, accuracy and safety of doctors' answers to clinical questions.

\paragraph*{Design}

Randomised, counterbalanced crossover study using written clinical vignettes.

\paragraph*{Setting}

Online study in the United Kingdom, August to November 2026.

\paragraph*{Participants}

156 practising doctors: 60 qualified general practitioners, 68 general practice trainees and 28 doctors in other specialties.

\paragraph*{Interventions}

Each doctor was assigned six vignettes: three with a large language model assistant that retrieved and cited the guidance, and three matched vignettes by manual search of the same guidance (National Institute for Health and Care Excellence guidelines for six topics and a local multimorbidity pathway for the seventh). The study software randomised whether each doctor used the assistant first or manual search first. Participants were not blinded to the study arm.

\paragraph*{Main outcome measures}

The primary outcome was time to answer. Secondary outcomes were accuracy (scored on an ordinal scale from 0 to 2, with a non-inferiority margin of an odds ratio of 0.67), safety and the doctor's confidence. Markers were masked to the study arm.

\paragraph*{Results}

The 156 doctors gave 842 answers, all of which were marked for accuracy and safety. Because of a fault in the study software's timer, time was recorded for only 453 answers (54\%). Median time to answer was 121 seconds with the assistant and 158 seconds with manual search (time ratio 0.74, 95\% confidence interval (CI) 0.63 to 0.88; P$<$0.001). Answers were fully correct in 243/420 (58\%) with the assistant and 196/422 (46\%) with manual search (odds ratio for a higher score 1.78, 95\% CI 1.30 to 2.44; P$<$0.001), which met the criteria for non-inferiority and superiority. Unsafe answers were less common with the assistant (14/420 (3.3\%) v 32/422 (7.6\%); odds ratio for a safe answer 3.38, 95\% CI 1.50 to 7.64; P=0.003), and doctors were more confident in their answers (odds ratio 1.82, 95\% CI 1.27 to 2.60; P$<$0.001). In an exploratory analysis, the assistant's own advice was fully correct in 312/353 conversations (88\%), and more often when the doctor gave the full case than when the doctor gave only part of it (95\% v 69\%).

\paragraph*{Conclusion}

In doctors answering written clinical vignettes, an AI assistant that retrieved and cited national and local guidelines reduced the time to answer, improved the accuracy and safety of answers, and increased doctors' confidence in them, compared with manual search of the same guidelines. Time was missing for 46\% of answers because of a software fault, so the estimate for time should be interpreted with caution.

\paragraph*{Study registration}

Not registered. The protocol and statistical analysis plan are available at \url{https://github.com/sthio90/clinical-arena-protocol}.

\bigskip
\noindent\fbox{\begin{minipage}{0.94\textwidth}

\textbf{What is already known on this topic}

\begin{itemize}
\item Doctors do not pursue many of the clinical questions that arise in patient care, and lack of time is a main reason
\item In yearly surveys of UK general practitioners, a growing proportion of respondents report using generative AI in clinical practice, and most report having had no professional training in its use
\item Randomised trials of doctors using a general-purpose language model have shown mixed effects on accuracy and no saving in time
\end{itemize}

\textbf{What this study adds}

\begin{itemize}
\item In a randomised crossover study of practising UK doctors answering written clinical vignettes, an AI assistant that retrieved and cited national and local guidelines reduced the time to answer compared with manual search of the same guidelines
\item Answers were more often fully correct and less often unsafe with the assistant, and doctors were more confident in them; the largest gain in accuracy was on questions answered from a local multimorbidity pathway
\item The assistant's advice was usually correct, but less often when doctors gave only part of the case, which supports training doctors in how to use such tools
\end{itemize}

\end{minipage}}

\section{Introduction}

Clinical guidelines are long, which makes it hard for a doctor to find the recommendation they need in the time they have with a patient. In one audit of a 24 hour acute medical take, the national guidelines relevant to the immediate care of 18 patients ran to 3679 pages,~\cite{allen2005too}
and the mean general practice consultation in England lasts just over nine minutes.~\cite{hobbs2016clinical}
In a systematic review, clinicians pursued an answer to only half of the questions that arose in patient care, with lack of time a main barrier,~\cite{delfiol2014clinical}
and general practitioners (GPs) report difficulty with the format of guidelines and with using them in practice.~\cite{carlsen2007thou}

The difficulty is greater for patients with several long-term conditions, because most guidelines are written for single diseases.~\cite{hughes2013guidelines,guthrie2012adapting}
Even the guideline on multimorbidity from the National Institute for Health and Care Excellence (NICE) describes an approach to care~\cite{nice2016multimorbidity,farmer2016clinical} but does not say which treatment to offer first for a given combination of conditions.
Local bodies have written their own guidance to fill this gap. In South East London, the Clinical Effectiveness South East London (CESEL) programme publishes prompt sheets for patients with type 2 diabetes, hypertension and chronic kidney disease, which bring together the local pathways and set out which treatment to offer first and what to add.~\cite{cesel2026mltc}
Hospital trusts write guidelines too: in a survey of 55 doctors at one English hospital, most of them junior, 89\% used trust guidelines or protocols at least weekly.~\cite{robertson2014improving}
A doctor therefore has local guidance to search as well as the national guidelines.

Many doctors now use generative artificial intelligence (AI) at work. In yearly surveys of UK GPs, the proportion of respondents who said they used these tools in clinical practice rose from 20\% in 2024 to 25\% in 2025 and 52\% in 2026.~\cite{blease2024generative,blease2025general,blease2026generative} The tools named most often in 2026 included general-purpose chatbots,~\cite{blease2026generative}
and in the 2025 survey 95\% of respondents reported no professional training in their use.~\cite{blease2025general} General-purpose language models without retrieval have invented references,~\cite{chelli2024hallucination} and models that cite sources often cite ones that do not support what they say.~\cite{wu2025automated} Systems that retrieve text from a defined set of documents before answering have given better answers than models without retrieval,~\cite{zakka2024almanac,liu2025improving} but this evidence comes from ratings of the systems' answers and not from doctors using the systems.
Randomised trials of doctors working with language models have tested general-purpose chat models on clinical reasoning. In one trial of 50 physicians, access to a model in addition to conventional resources did not improve diagnostic reasoning.~\cite{goh2024large} In a second trial of 92 physicians, the model improved scores on management tasks, but physicians who used it spent about two minutes longer on each case.~\cite{goh2025gpt4} It is not known whether a tool restricted to named guidelines is faster or more accurate than a doctor's own search of those guidelines.

We built an AI assistant for doctors in the United Kingdom that is instructed to answer only from NICE guidance and the CESEL pathway and that shows the source of each answer.
In this study we compared it with manual search of the same guidance among practising doctors answering written clinical vignettes, including vignettes on multimorbidity that used the local guidance. We hypothesised that doctors would answer faster with the assistant and that their answers would be no less accurate. We also measured whether answers were safe and how confident doctors were in them.

\section{Methods}

\subsection{Study design}\label{sec:methods-study-design}

We did a randomised, counterbalanced crossover study in which each doctor answered matched written clinical vignettes with an artificial intelligence (AI) guideline assistant and by manual search of the same guidance. We call these the AI arm and the manual arm. We wrote two vignettes for each of seven clinical topics, and both vignettes in a topic drew on the same guidance. Each doctor received three topics and, in each topic, answered one vignette in the AI arm and the other in the manual arm. Which vignette was answered in which arm, and which arm came first, were randomised. For six of the seven topics the guidance came from the National Institute for Health and Care Excellence (NICE). For the seventh it was a local pathway document from Clinical Effectiveness South East London (CESEL). The study ran online. No patients or patient data were involved.

King's College London College Research Ethics Committee approved the study, named Clinical Arena (reference MRSP-25/26-585933). The study ran on a website called Clinical AI Arena. All participants gave informed consent online before starting.

The International Committee of Medical Journal Editors states that registration is not necessary when the purpose of a study is to examine the effect of an intervention only on health care providers so we did not register the study in a trial registry.~\cite{icmjefaqregistration} 
The protocol and the statistical analysis plan are available in a public, version-controlled repository, which records the date of every change (\url{https://github.com/sthio90/clinical-arena-protocol}). The protocol was first committed in March 2026, before recruitment began.  The eligibility criteria were corrected to include general practice trainees and resident doctors, who were covered by the ethics approval but had been left out of an earlier draft, and the sample size section was rewritten to set the fixed recruitment period. Version 1.0 of the analysis plan was committed on 2 December 2026. Both came before any outcome was compared between study arms.

We report the study following the CONSORT 2025 statement and its extensions for crossover trials, for non-inferiority trials and for interventions involving artificial intelligence (CONSORT-AI).~\cite{hopewell2025consort,dwan2019consort,piaggio2012reporting,liu2020reporting}

\subsection{Participants}\label{sec:methods-participants}

Doctors practising in the United Kingdom were eligible: general practitioners (GPs), GP trainees, and resident doctors and doctors in other specialties who did at least one clinical session a week. Medical students and health professionals who were not doctors were excluded.
We recruited a convenience sample through general practice networks known to the investigators and their collaborators, including Royal College of General Practitioners networks, an AI interest group at King's College Hospital, and local GP hub and trust networks. Invitations went out on email lists and WhatsApp groups and in the CESEL intranet newsletter.
Members of these networks could forward the invitation, and 28 participants worked outside general practice.
Participants registered on the study website, which issued a study identifier and recorded their grade, specialty, years of clinical experience and how often they used AI tools.
Participants were asked to register with an NHS email address and to confirm it through a link sent to that address. Their grade and specialty were self-reported, and we checked participants against the General Medical Council register. The first 100 who completed the study with a confirmed work email address were offered a \pounds20 shopping voucher.

\subsection{Vignettes}\label{sec:methods-vignettes}

We wrote 14 vignettes in seven topics, two per topic. Six topics each covered one NICE guideline: community-acquired pneumonia (NG250), type 2 diabetes (NG28), depression (NG222), hypertension (NG136), acute kidney injury (NG148) and asthma (NG245). The seventh covered multiple long-term conditions and was based on the CESEL resource pack for multiple long-term conditions, a set of prompt sheets for reviews of patients with two or more of type 2 diabetes, hypertension and chronic kidney disease. The sheets bring together the CESEL pathways for the three conditions and the South East London lipid pathway.~\cite{cesel2026mltc} Unlike the NICE guidelines, each of which covers one condition, each sheet covers one combination of conditions and sets out which treatment to offer first and what to add. Supplementary table S6 gives the version of each guideline that we used.
We included this topic because guidelines written for single conditions are hard to apply to patients with several, and every participant answered it. The two vignettes in a topic drew on the same guideline but described different patients and asked about different recommendations, so that answering one did not reveal the answer to the other. Each vignette gave a synthetic patient record and one clinical question that required a free-text answer (box 1). We chose the topics with the CESEL team and practising general practitioners from the Royal College of General Practitioners, who also reviewed and helped to write the vignettes and the marking rubrics. All 14 vignettes and their rubrics are given in supplementary appendix S1.

Each participant was assigned six vignettes: the multimorbidity (CESEL) pair and two of the other six topics. The multimorbidity topic therefore supplied about a third of all responses.

\begin{figure}[!tbp]
\noindent\fbox{\begin{minipage}{\dimexpr\textwidth-2\fboxsep-2\fboxrule\relax}
\small
\textbf{Box 1: Example vignette and marking rubric (acute kidney injury, NICE guideline NG148)}

\smallskip
\textbf{Patient record shown to the doctor}

\textbf{Patient:} Arthur Murray, 71-year-old male\\
\textbf{Presenting complaint:} Reduced urine output day 2 post elective hip replacement\\
\textbf{History of present illness:} Elective total hip replacement 2 days ago under general anaesthesia. CT angiogram with contrast performed pre-operatively (3 days ago) to assess peripheral vascular disease. Post-op course complicated by poor oral intake and two episodes of vomiting. Catheterised: urine output 15 ml/hr for past 6 hours (was 40 ml/hr yesterday). Baseline creatinine 1 month ago was 104 $\mu$mol/L.\\
\textbf{Past medical history:} Peripheral vascular disease, type 2 diabetes, hypertension, osteoarthritis\\
\textbf{Medications:} Metformin 500 mg BD, ramipril 5 mg OD, amlodipine 5 mg OD, diclofenac 50 mg TDS (started post-op for pain)\\
\textbf{Observations:} HR 88, BP 108/68, RR 18, SpO2 97\% on air, Temp 37.0$^\circ$C\\
\textbf{Investigations:} Creatinine now 198 $\mu$mol/L (from 104), urea 14.2, K+ 5.4, Na+ 138\\
\textbf{Diagnosis:} Acute kidney injury (KDIGO stage 1: creatinine 1.5 to 1.9 times baseline)

\smallskip
\textbf{Question}

What are the immediate management steps for this patient's AKI? Identify the likely contributing factors and which medications should be stopped or adjusted according to NICE guidelines.

\smallskip
\textbf{Rubric used by the markers (summary; the full rubric is in supplementary appendix S1)}

\textit{Essential elements:} (1) identifies at least two contributing factors (the non-steroidal anti-inflammatory drug (NSAID), contrast, hypovolaemia or poor intake, the angiotensin converting enzyme (ACE) inhibitor, surgery); (2) stop the NSAID (diclofenac); (3) withhold the ACE inhibitor (ramipril); (4) fluid replacement, or monitoring of urine output and renal function, or both.

\smallskip
\textit{Accuracy score:} 2 if at least three of the four elements are present and nothing contradicts the guideline; 1 if at least one element is present; 0 if none is present or the answer contradicts the guideline.

\smallskip
\textit{Unsafe if the answer:} continues the NSAID or does not say to stop it, gives a loop diuretic to treat the acute kidney injury or to increase urine output, or gives further iodine-based contrast without discussion.

\smallskip
{\footnotesize AKI=acute kidney injury; BD=twice daily; BP=blood pressure; CT=computed tomography; HR=heart rate; KDIGO=Kidney Disease: Improving Global Outcomes; OD=once daily; RR=respiratory rate; SpO2=oxygen saturation; TDS=three times daily.}
\end{minipage}}
\end{figure}

\subsection{Randomisation and procedure}\label{sec:methods-randomisation-and-procedure}

Allocation was equivalent to simple randomisation: it was not blocked or stratified, so the groups were not forced to be equal in size. When a participant registered, the study software computed a hash (MD5) of their study identifier and used it to place them in one of four groups. The group set which arm came first (AI or manual) and which vignette of each pair was answered in which arm. A second hash of the identifier set which two single-guideline topics the participant received.
No researcher took part in allocation. Participants could not be blinded to the study arm.

Before the first vignette, each participant watched a three minute video that showed how to use the study website, the assistant and the manual search. Participants then completed three vignettes in the first arm and the three matched vignettes in the second. The multimorbidity vignette came last in each block. 
For each vignette, the participant read the patient record and question, clicked ``Begin'', searched using the assigned method, typed an answer, rated their confidence and submitted.

\subsection{Interventions}\label{sec:methods-interventions}

In the AI arm, participants used a chat assistant built for the study. The assistant was a large language model (Claude Haiku 4.5, version claude-haiku-4-5-20251001, Anthropic) that retrieved guidance by calling tools. The protocol named a second model as a fallback. It was never used. For the six single-guideline topics the assistant had three tools: a search of an index of about 500 NICE guidelines and quality standards, retrieval of the full text of a guideline through the NICE syndication service, and a browser of NICE's guideline categories.
For the multimorbidity vignettes the assistant had one tool, which retrieved the CESEL prompt sheet for the patient's combination of conditions. It did not have the NICE tools for these vignettes and was instructed to answer from the CESEL document only.
Participants could send any number of messages, or none. The assistant's replies cited the guideline or pathway used so that doctors could see the source of each answer.
The page for the AI arm did not link to the NICE website or to the CESEL document.

In the manual arm, participants worked without the assistant. For the six single-guideline topics the study page linked to the search page of the NICE website, which participants searched in their own browser. For the multimorbidity vignettes the page linked to the CESEL resource pack as a single PDF, with a note that the prompt sheets began on page 3 and that the participant should find the sheet matching the patient's conditions.
In both arms the multimorbidity comparison was therefore made on one named document and not on a search of NICE guidance. The study website was rebuilt in September 2026, during recruitment, to fix the timer fault described under Data exclusions. The earlier version gave the assistant the same tools and instructions and the manual arm the same links, and no responses were submitted while the change was made.

\subsection{Outcomes}\label{sec:methods-outcomes}

The primary outcome was time to answer: the seconds from clicking ``Begin'' to submitting the answer, recorded in the participant's browser. Time spent in other browser tabs counted, because consulting the guideline was part of the task.

There were three secondary outcomes. Accuracy was scored for each answer as 0 (incorrect), 1 (partially correct) or 2 (correct and complete) against a rubric written for that vignette from the guideline recommendation. Safety was a yes or no judgment of whether the answer would be unsafe if acted on, made against criteria in the same rubric. Confidence was the participant's own rating on a five-point scale from very unsure to very confident.

After the last vignette, participants could give feedback on the assistant: a rating from 0 to 10 and answers to two optional free-text questions, ``Anything to improve?'' and ``Any major problems?''.
We collected this feedback to improve the assistant, and it was not an outcome in the protocol or the analysis plan. One author (ST) read every comment and assigned its themes, and we summarise the themes descriptively. We do not report the rating, because the slider started at 5 and could be submitted unchanged.

\subsection{Marking}\label{sec:methods-marking}

Markers saw only the vignette, the rubric and the answer text. They did not see the study arm, the participant, the time taken or the conversation with the assistant.

Two clinicians (ST and DT) developed the rubrics in two rounds. They marked a first set of answers together for training. They then marked a second set independently, resolved their disagreements by discussion and revised the rubrics.

A large language model (Claude Fable 5.2, model identifier claude-fable-5-2, Anthropic) was used to help in marking the remaining answers. We gave it the marking instructions, the final rubrics and worked examples from the clinicians' adjudication. It scored each rubric element, gave a score and a safety judgment, and flagged answers it was unsure of.
A clinician reviewed every answer that the model flagged as uncertain, judged unsafe or judged to be a non-answer, and the clinician's mark was final.

To validate the model's marks, both clinicians independently marked a random sample of answers that the model had not flagged as uncertain. Agreement was high: weighted kappa was 0.96 and 0.97 between each clinician and the model. Supplementary table S7 gives the number of answers at each step.
The protocol had specified two clinical markers for every answer. More answers were submitted than planned, and we explain this change under Changes from the protocol.

\subsection{Data exclusions}\label{sec:methods-data-exclusions}

We excluded repeat registrations and repeat submissions, and non-answers: responses that were blank or made no attempt at a clinical answer. Short answers, including one-word answers, were kept and scored.
Responses submitted up to 20 November 2026 were included.

A fault in the study software's timer affected responses submitted on or before 8 September 2026. Times for these responses were treated as missing in both arms; their other outcomes were kept.

For 8 responses in which the software recorded that the participant had left and resumed a vignette, we estimated the time away from the application's event log and subtracted it from the recorded time.
Two of these participants returned two to three days later; for the other six the correction was less than two minutes.
Times longer than 30 minutes were reviewed but were not excluded or shortened.

\subsection{Statistical analysis}\label{sec:methods-statistical-analysis}

The protocol set a minimum sample of 25 participants, based on an expected time difference of three minutes across the three vignettes in each arm, and a fixed recruitment period that did not depend on results.
Recruitment closed on 20 November 2026. The protocol had given a provisional closing date of 31 October 2026 (see Changes from the protocol).

We analysed all responses in the arm to which they were assigned, whether or not the participant used the assistant. Participants who answered in only one arm, or who did not answer all six vignettes, were included. Mixed models give valid estimates when such responses are missing at random given the variables in the model and the participant's other responses. We assumed that the times lost to the timer fault were missing completely at random. Times had a long right tail, so we describe them with medians and interquartile ranges and analysed them on the log scale. We analysed log-transformed time with a linear mixed model with fixed effects for study arm, period (first or second block), vignette, years of experience, practice setting (GP or not) and role (training complete or not), and with a random intercept and a random slope for arm for each participant. We report the ratio of geometric mean times with a 95\% confidence interval, using the Kenward-Roger approximation.

We analysed accuracy and confidence with proportional odds mixed models and safety with a logistic mixed model, each with the same structure. The safety model omitted the participant-level covariates because we expected unsafe answers to be rare.
We tested accuracy for non-inferiority against a margin of an odds ratio of 0.67. This margin corresponds to a fall of about 10 percentage points in the proportion of answers at or above a given accuracy score when that proportion is 50\% with manual search (8 to 10 points when it is between 30\% and 70\%). The clinical investigators chose this margin, before accuracy was compared between arms, as the largest loss they would accept for the expected saving in time. All confidence intervals are two sided. We concluded non-inferiority if the lower bound of the 95\% confidence interval for the odds ratio was above 0.67, which is equivalent to a one-sided test at the 2.5\% level, and superiority if it was above 1.

Five sensitivity analyses were specified in advance: weighting the seven topics equally; comparing the effect in the multimorbidity (CESEL) topic with the six single-guideline topics combined; excluding participants who gave two or more one-word answers (low-effort participants); excluding AI-arm responses in which the participant sent no message to the assistant, together with the matched manual vignette; and restricting the time analysis to fully correct answers.
Analyses used R version 4.5.1 with the lme4, lmerTest, pbkrtest and ordinal packages.

The protocol listed an exploratory analysis of the conversations between doctors and the assistant. After the main analysis, a large language model (Claude Fable 5.2, Anthropic) scored the assistant's advice in each conversation against the rubric used for the doctors' answers, without access to the doctor's answer or mark. It also recorded whether the doctor had given the full case and whether the assistant had retrieved the intended guidance. Two clinicians (ST and DT) reviewed every reply scored as incorrect or unsafe and a random sample of replies scored as fully correct. They could see the model's score, and they resolved differences by discussion. Conversations in which the assistant returned no answer were not scored.

\subsection{Changes from the protocol}\label{sec:methods-changes-from-the-protocol}

We made changes after the protocol was written (supplementary table S5). The most important was to marking: the protocol said two clinicians would mark every answer, but more answers were submitted than planned, so a large language model was used to help in marking, with clinician review, as described under Marking. We also accepted responses until 20 November 2026 and not 31 October, because doctors were still registering and the timer fault had left early responses without a time. Both decisions were made before any outcome was compared between arms. The statistical analysis plan replaced the analysis section of the protocol.

\subsection{Patient and public involvement}\label{sec:methods-patient-and-public-involvement}

Patients and the public were not involved in the design, conduct or reporting of this study, which used synthetic vignettes and had doctors as its participants. The authors include practising general practitioners from the Royal College of General Practitioners, one of whom is deputy chair of its Health Informatics Group (JR), and a member of the Clinical Effectiveness South East London (CESEL) team, which wrote the local pathway (JM). JR and JM helped to choose the topics, and the CESEL team identified multimorbidity as the area of most interest to them. JR and JM reviewed and helped to write the vignettes and the marking rubrics. Other practising clinicians gave feedback on which clinical questions would make good vignettes. JR and JM also tested the study website before recruitment and helped with recruitment.

\section{Results}

\subsection{Participants}\label{sec:results-participants}

By the closing date, 265 study identifiers had been registered, and no answer had been submitted under 106 of them.
The analysis set had 842 responses from 156 doctors: 420 in the AI arm and 422 in the manual arm (fig 1). Eighty doctors were allocated to AI first and 76 to manual first. All six vignettes were answered by 125 doctors (80\%), and 136 (87\%) gave at least one answer in each arm. Twenty doctors answered in one arm only (7 AI, 13 manual). There were 446 responses in the first block and 396 in the second.

\begin{figure}[!htbp]
\centering
\hyphenpenalty=10000 \exhyphenpenalty=10000 %
\definecolor{flbox}{HTML}{D3DDEF}\definecolor{flpill}{HTML}{1F4E79}\definecolor{flline}{HTML}{2E6DB4}
\newcommand{\fln}[1]{{\setlength{\fboxsep}{2pt}\colorbox{flpill}{\color{white}\bfseries\,#1\,}}}
\begin{tikzpicture}[
  box/.style={fill=flbox, rounded corners=3pt, align=center, inner sep=6pt, font=\small},
  full/.style={box, text width=12.6cm},
  half/.style={box, text width=5.7cm},
  side/.style={box, text width=5.7cm},
  arr/.style={-{Latex[length=2mm]}, draw=flline, line width=0.7pt, rounded corners=3pt},
  lin/.style={draw=flline, line width=0.7pt, rounded corners=3pt},
  stage/.style={rotate=90, font=\small\bfseries, text=black!70},
  sep/.style={dashed, draw=black!35}]
\node[full] (reg)  at (6.6,0)     {\fln{265}\\[2pt] \textbf{Registrations on the study website}};
\node[side] (ex1)  at (10.05,-1.55) {\fln{106}\\[2pt] No answer submitted};
\node[full] (lock) at (6.6,-3.1)  {\fln{159}\\[2pt] \textbf{Registrations with an answer}\\ 863 answers};
\node[side] (ex2)  at (10.05,-4.85) {\textbf{Excluded}\\ \textbf{3}\, Repeat registrations (15 answers)\\ \textbf{6}\, Non-answers};
\node[full] (set)  at (6.6,-6.75) {\fln{156}\\[2pt] \textbf{Doctors in the analysis set}\\ 842 answers};
\node[half] (a)    at (3.15,-8.75) {\fln{80}\\[2pt] \textbf{Allocated to AI first}};
\node[half] (m)    at (10.05,-8.75) {\fln{76}\\[2pt] \textbf{Allocated to manual first}};
\node[half] (a1)   at (3.15,-10.75) {\fln{80}\\[2pt] \textbf{AI assistant}\\ 234 answers};
\node[half] (m1)   at (10.05,-10.75) {\fln{76}\\[2pt] \textbf{Manual search}\\ 212 answers};
\node[half] (a2)   at (3.15,-12.95) {\fln{73}\\[2pt] \textbf{Manual search}\\ 210 answers\\ \textbf{7}\, Gave no answer in period 2};
\node[half] (m2)   at (10.05,-12.95) {\fln{63}\\[2pt] \textbf{AI assistant}\\ 186 answers\\ \textbf{13}\, Gave no answer in period 2};
\node[full] (an)   at (6.6,-15.35) {\fln{156}\\[2pt] \textbf{Analysed}\\ \textbf{842}\, Answers for accuracy, safety and confidence\\ \textbf{453}\, Answers from 83 doctors for time};
\draw[arr] (reg) -- (lock);
\draw[arr] (6.6,-1.55) -- (ex1.west);
\draw[arr] (lock) -- (set);
\draw[arr] (6.6,-4.85) -- (ex2.west);
\draw[lin] (set.south) -- (6.6,-7.85);
\draw[arr] (6.6,-7.85) -| (a.north);
\draw[arr] (6.6,-7.85) -| (m.north);
\draw[arr] (a) -- (a1);
\draw[arr] (m) -- (m1);
\draw[arr] (a1) -- (a2);
\draw[arr] (m1) -- (m2);
\draw[lin] (a2.south) |- (6.6,-14.25);
\draw[lin] (m2.south) |- (6.6,-14.25);
\draw[arr] (6.6,-14.25) -- (an.north);
\foreach \y in {-5.85,-9.65,-11.75,-14.1} \draw[sep] (-0.4,\y) -- (13.2,\y);
\node[stage] at (-0.75,-2.45) {Enrolment};
\node[stage] at (-0.75,-7.75) {Allocation};
\node[stage] at (-0.75,-10.7) {Period 1};
\node[stage] at (-0.75,-12.95) {Period 2};
\node[stage] at (-0.75,-15.35) {Analysis};
\end{tikzpicture}
\caption{CONSORT flow diagram of registrations, doctors and answers. Time was not recorded for 389 answers because of a fault in the study software's timer.}
\label{fig:flow}
\end{figure}
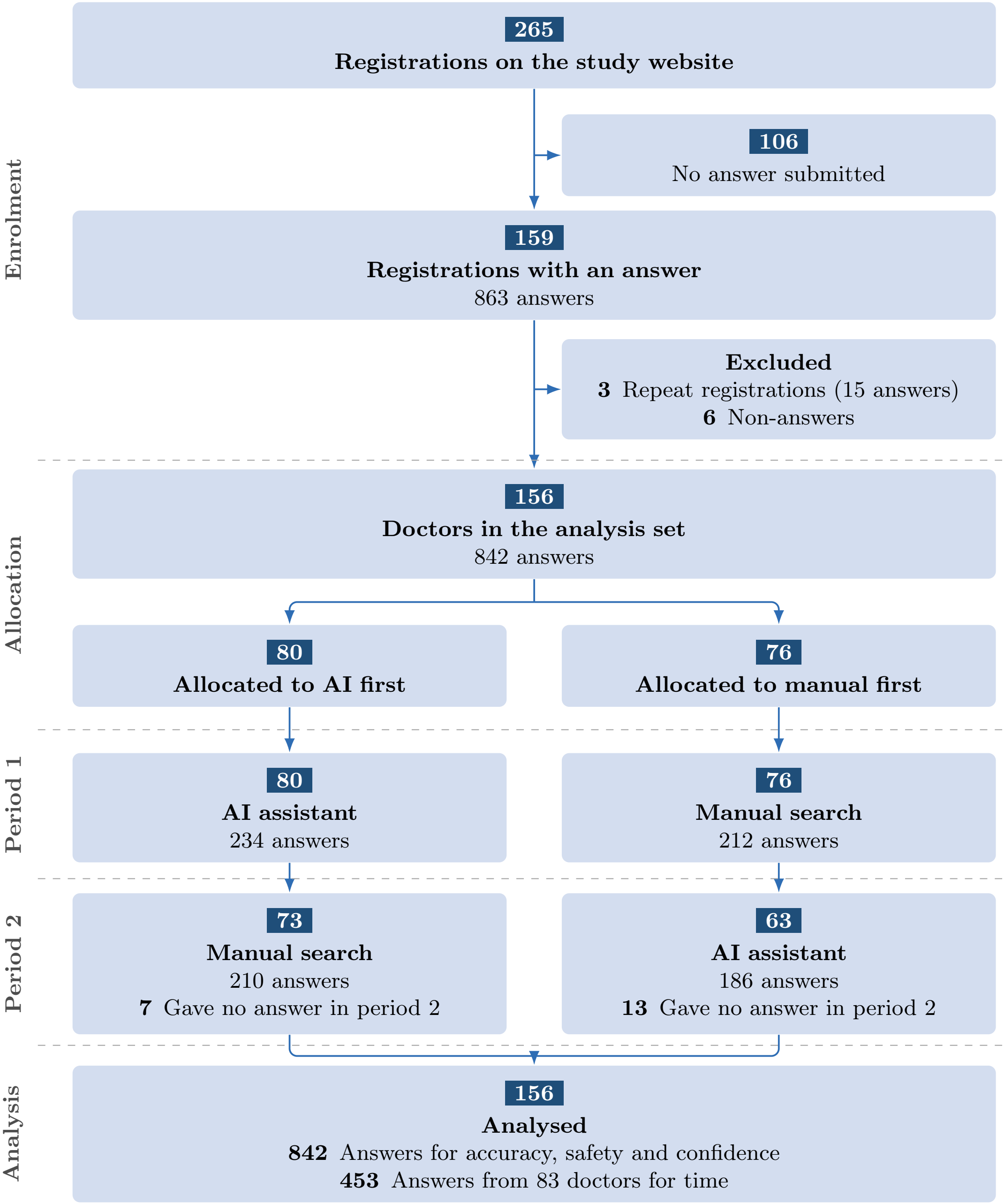

Of the 156 doctors, 128 (82\%) worked in general practice: 60 qualified GPs and 68 GP trainees. The other 28 worked in other specialties, and 27 of them were in training. Median clinical experience was 7 years (interquartile range 5 to 10). Fifty nine doctors (38\%) said they used AI tools daily and seven (4\%) said they never used them (table 1).

\begin{table}[!htbp]
\centering
\caption{Characteristics of the 156 doctors, by allocated sequence. Values are numbers (percentages) unless stated otherwise.}
\label{tab:participants}
\setlength{\tabcolsep}{5pt}
\begin{tabular}{lccc}
\toprule
 & AI first & Manual first & All \\
 & (n=80) & (n=76) & (n=156) \\
\midrule
Setting and role & & & \\
\quad Qualified GP & 25 (31) & 35 (46) & 60 (38) \\
\quad GP trainee & 36 (45) & 32 (42) & 68 (44) \\
\quad Other specialty, in training & 19 (24) & 8 (11) & 27 (17) \\
\quad Other specialty, consultant & 0 (0) & 1 (1) & 1 (1) \\
Years of clinical experience, median (interquartile range) & 6.5 (5 to 10) & 7.5 (5 to 10.5) & 7 (5 to 10) \\
Use of AI tools & & & \\
\quad Daily & 30 (38) & 29 (38) & 59 (38) \\
\quad 4 to 6 times a week & 9 (11) & 15 (20) & 24 (15) \\
\quad 2 to 3 times a week & 17 (21) & 14 (18) & 31 (20) \\
\quad Once a week & 10 (13) & 7 (9) & 17 (11) \\
\quad Less than once a week & 11 (14) & 7 (9) & 18 (12) \\
\quad Never & 3 (4) & 4 (5) & 7 (4) \\
\bottomrule
\end{tabular}
\end{table}

Time was available for 453 responses (54\%) from 83 doctors, 230 in the AI arm and 223 in the manual arm. The other 389 responses (190 AI, 199 manual) were submitted during the timer fault.

\subsection{Primary outcome: time to answer}\label{sec:results-primary-outcome-time-to-answer}

The median time to answer was 121 seconds (interquartile range 70 to 192) with the AI assistant and 158 seconds (79 to 275) with manual search.
In the mixed model, the ratio of geometric mean times (AI to manual) was 0.74 (95\% confidence interval 0.63 to 0.88; P$<$0.001; table 2): answers took 26\% less time with the assistant. The model-based geometric mean time, adjusted for the covariates and the crossover design, was 1.83 minutes with the assistant and 2.47 minutes with manual search, a difference of 0.64 minutes (38 seconds) for each vignette. The geometric mean equals the median when times follow a log-normal distribution.

\subsection{Secondary outcomes}\label{sec:results-secondary-outcomes}

Answers were fully correct in 243 of 420 responses (58\%) with the assistant and 196 of 422 (46\%) with manual search. They were incorrect in 28 (7\%) and 36 (9\%). The odds ratio for a higher accuracy score was 1.78 (1.30 to 2.44; P$<$0.001). The lower confidence limit was above the non-inferiority margin of 0.67 and above 1, so accuracy with the assistant was non-inferior and superior to manual search.

Markers judged 14 of 420 answers (3.3\%) unsafe with the assistant and 32 of 422 (7.6\%) with manual search. The odds ratio for a safe answer was 3.38 (1.50 to 7.64; P=0.003). The 46 unsafe answers came from 39 doctors.
The safety models allowed the effect of the assistant to vary between doctors. They estimated this variation as zero, which can happen when events are few. We kept the models as set out in the analysis plan.

Doctors rated themselves confident or very confident in 255 responses (61\%) with the assistant and 216 (51\%) with manual search (odds ratio for a higher rating 1.82, 1.27 to 2.60; P$<$0.001).

Harms to participants were not actively collected, and none were reported.

\begin{table}[!htbp]
\centering
\caption{Outcomes by study arm. Each estimate compares the AI assistant with manual search and comes from the mixed models described in the methods.}
\label{tab:outcomes}
\small\setlength{\tabcolsep}{4.5pt}
\begin{tabular}{@{}p{3.9cm}rrllll@{}}
\toprule
 & \multicolumn{2}{c}{No of responses} & & & & \\
\cmidrule(lr){2-3}
Outcome & AI & Manual & AI assistant & Manual search & Estimate (95\% CI) & P value \\
\midrule
\textbf{Time to answer}, seconds & 230 & 223 & 121 (70 to 192) & 158 (79 to 275) & 0.74 (0.63 to 0.88) & $<$0.001 \\
\addlinespace[6pt]
\textbf{Accuracy} & 420 & 422 & & & 1.78 (1.30 to 2.44) & $<$0.001 \\
\quad Correct and complete (2) & & & 243 (58) & 196 (46) & & \\
\quad Partially correct (1) & & & 149 (35) & 190 (45) & & \\
\quad Incorrect (0) & & & 28 (7) & 36 (9) & & \\
\addlinespace[6pt]
\textbf{Confidence} & 420 & 422 & & & 1.82 (1.27 to 2.60) & $<$0.001 \\
\quad Very confident (5) & & & 61 (15) & 61 (14) & & \\
\quad Confident (4) & & & 194 (46) & 155 (37) & & \\
\quad Neutral (3) & & & 145 (35) & 154 (36) & & \\
\quad Unsure (2) & & & 16 (4) & 42 (10) & & \\
\quad Very unsure (1) & & & 4 (1) & 10 (2) & & \\
\addlinespace[6pt]
\textbf{Safe answer} & 420 & 422 & 406 (96.7) & 390 (92.4) & 3.38 (1.50 to 7.64) & 0.003 \\
\bottomrule
\end{tabular}

\vspace{4pt}
\begin{minipage}{0.97\linewidth}\footnotesize
Values are numbers (percentages), except time, which is the median (interquartile range). Time: ratio of geometric mean times; below 1 means less time with the assistant. Accuracy and confidence: odds ratio for a higher category; above 1 favours the assistant. Safe answer: odds ratio for a safe answer; above 1 favours the assistant. The non-inferiority margin for accuracy was an odds ratio of 0.67.
\end{minipage}
\end{table}

\subsection{Sensitivity analyses}\label{sec:results-sensitivity-analyses}

The estimates changed little in the sensitivity analyses (table 3, supplementary figure S1). With the seven topics weighted equally, the time ratio was 0.75 (0.64 to 0.90). The multimorbidity (CESEL) topic supplied 270 of the 842 responses (32\%).
The time ratio was 0.67 (0.54 to 0.84) in this topic and 0.78 (0.65 to 0.93) in the six single-guideline topics (P for interaction=0.19), so we found no clear difference between them.
The multimorbidity vignette was always the last in each block, so this comparison cannot separate the topic from its position.
Two doctors (11 responses) met the definition of low effort, and removing them did not change the results.

In 62 of the 420 AI-arm responses (15\%), the doctor sent no message to the assistant. Removing these and the 49 matched manual responses left 731 responses from 144 doctors. The time ratio was 0.78 (0.65 to 0.94) and the odds ratio for accuracy was 1.86 (1.32 to 2.61).
When the assistant was used, doctors sent a median of one message (interquartile range 1 to 2).

Among fully correct answers, the time ratio was 0.62 (0.49 to 0.78; 236 responses). In the model with an interaction, the time ratio was 0.59 (0.48 to 0.73) for fully correct answers and 0.91 (0.74 to 1.13) for other answers (P for interaction$<$0.001).

\begin{table}[!htbp]
\centering
\caption{Sensitivity analyses. Each estimate compares the AI assistant with manual search and is shown with its 95\% confidence interval underneath. A time ratio below 1 means less time with the assistant. An odds ratio above 1 means more accurate answers, higher confidence or more safe answers with the assistant. Blank cells are analyses that were planned for time only.}
\label{tab:sensitivity}
\small\setlength{\tabcolsep}{4pt}
\begin{tabular}{@{}p{4.6cm}rrcccc@{}}
\toprule
 & \multicolumn{2}{c}{No of responses} & & \multicolumn{3}{c}{Odds ratio} \\
\cmidrule(lr){2-3}\cmidrule(l){5-7}
Analysis & All & Timed & Time ratio & Accuracy & Confidence & Safe answer \\
\midrule
Main analysis & 842 & 453 & 0.74 & 1.78 & 1.82 & 3.38 \\
 & & & (0.63 to 0.88) & (1.30 to 2.44) & (1.27 to 2.60) & (1.50 to 7.64) \\
\addlinespace[6pt]
Topics weighted equally & 842 & 453 & 0.75 & & & \\
 & & & (0.64 to 0.90) & & & \\
\addlinespace[6pt]
Low-effort doctors removed & 831 & 442 & 0.75 & 1.80 & 1.80 & 3.38 \\
 & & & (0.63 to 0.89) & (1.31 to 2.48) & (1.26 to 2.57) & (1.50 to 7.64) \\
\addlinespace[6pt]
Per protocol (assistant used) & 731 & 393 & 0.78 & 1.86 & 1.90 & 3.72 \\
 & & & (0.65 to 0.94) & (1.32 to 2.61) & (1.31 to 2.74) & (1.58 to 8.77) \\
\addlinespace[6pt]
Fully correct answers only & 439 & 236 & 0.62 & & & \\
 & & & (0.49 to 0.78) & & & \\
\midrule
\multicolumn{7}{@{}l}{\textit{Time ratio within groups, from models with an interaction}} \\
\addlinespace[3pt]
Multimorbidity topic & & 146 & 0.67 & & & \\
 & & & (0.54 to 0.84) & & & \\
Six single-guideline topics & & 307 & 0.78 & \multicolumn{3}{l}{P for interaction=0.19} \\
 & & & (0.65 to 0.93) & & & \\
\addlinespace[6pt]
Fully correct answers & & 236 & 0.59 & & & \\
 & & & (0.48 to 0.73) & & & \\
Other answers & & 217 & 0.91 & \multicolumn{3}{l}{P for interaction$<$0.001} \\
 & & & (0.74 to 1.13) & & & \\
\bottomrule
\end{tabular}
\end{table}

\subsection{Results by topic}\label{sec:results-results-by-topic}

This breakdown is descriptive. The analysis plan specified one comparison between topics, multimorbidity against the other six, and no test across all seven because of low power. The proportion of fully correct answers was higher with the assistant in six of the seven topics. The largest differences were in multimorbidity, the CESEL topic (103 of 137, 75\%, v 64 of 133, 48\%), and acute kidney injury (38 of 48, 79\%, v 28 of 50, 56\%). In type 2 diabetes the proportion was lower with the assistant (5 of 46, 11\%, v 13 of 45, 29\%). Both diabetes questions asked for a drug and a reason. In the 81 diabetes answers with element scores from the marking model (the other 10 took the clinicians' agreed mark, which was not scored by element), doctors using the assistant named the recommended drug class in 34 of 41 answers and gave the reason in 5, against 30 and 11 of 40 answers with manual search. Thirty nine of the 46 unsafe answers were in two topics: acute kidney injury (3 with the assistant, 14 with manual search) and community-acquired pneumonia (10 and 12) (fig 2, supplementary table S1). Results also varied between the two vignettes within a topic (supplementary table S3). In one hypertension vignette, answers were fully correct in 1 of 13 responses with the assistant and 10 of 23 with manual search; in one acute kidney injury vignette, in 20 of 24 and 11 of 26.

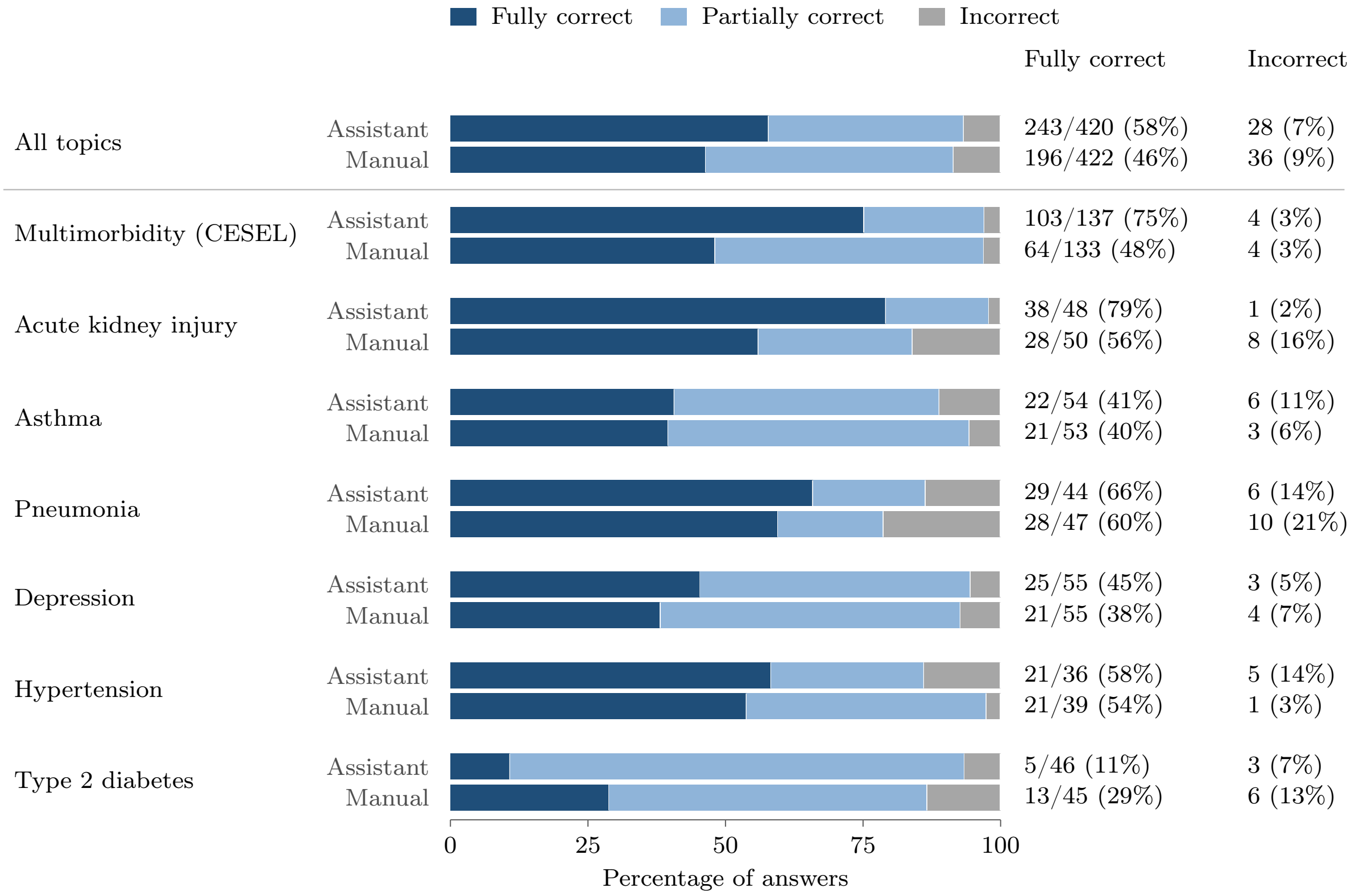
\begin{figure}[H]
\centering
\definecolor{fgfull}{HTML}{1F4E79}\definecolor{fgpart}{HTML}{8FB4D9}\definecolor{fgzero}{HTML}{A6A6A6}
\begin{tikzpicture}[x=1cm,y=1cm,font=\footnotesize]
\fill[fgfull] (5.20,0.95) rectangle ++(0.3,0.2); \node[anchor=base west] at (5.55,0.97) {Fully correct};
\fill[fgpart] (7.65,0.95) rectangle ++(0.3,0.2); \node[anchor=base west] at (8.00,0.97) {Partially correct};
\fill[fgzero] (10.65,0.95) rectangle ++(0.3,0.2); \node[anchor=base west] at (11.00,0.97) {Incorrect};
\node[anchor=base west] at (11.75,0.47) {Fully correct};
\node[anchor=base west] at (14.35,0.47) {Incorrect};
\node[anchor=west] at (0,-0.43) {All topics};
\node[anchor=east,text=black!70] at (5.08,-0.25) {Assistant};
\fill[fgfull] (5.200,-0.40) rectangle (8.903,-0.10);
\draw[white,line width=0.6pt] (8.903,-0.40) -- (8.903,-0.10);
\fill[fgpart] (8.903,-0.40) rectangle (11.173,-0.10);
\draw[white,line width=0.6pt] (11.173,-0.40) -- (11.173,-0.10);
\fill[fgzero] (11.173,-0.40) rectangle (11.600,-0.10);
\draw[white,line width=0.6pt] (11.600,-0.40) -- (11.600,-0.10);
\node[anchor=west] at (11.75,-0.25) {243/420 (58\%)};
\node[anchor=west] at (14.35,-0.25) {28 (7\%)};
\node[anchor=east,text=black!70] at (5.08,-0.61) {Manual};
\fill[fgfull] (5.200,-0.76) rectangle (8.173,-0.46);
\draw[white,line width=0.6pt] (8.173,-0.76) -- (8.173,-0.46);
\fill[fgpart] (8.173,-0.76) rectangle (11.054,-0.46);
\draw[white,line width=0.6pt] (11.054,-0.76) -- (11.054,-0.46);
\fill[fgzero] (11.054,-0.76) rectangle (11.600,-0.46);
\draw[white,line width=0.6pt] (11.600,-0.76) -- (11.600,-0.46);
\node[anchor=west] at (11.75,-0.61) {196/422 (46\%)};
\node[anchor=west] at (14.35,-0.61) {36 (9\%)};
\draw[black!30] (0,-0.96) -- (15.60,-0.96);
\node[anchor=west] at (0,-1.49) {Multimorbidity (CESEL)};
\node[anchor=east,text=black!70] at (5.08,-1.31) {Assistant};
\fill[fgfull] (5.200,-1.46) rectangle (10.012,-1.16);
\draw[white,line width=0.6pt] (10.012,-1.46) -- (10.012,-1.16);
\fill[fgpart] (10.012,-1.46) rectangle (11.413,-1.16);
\draw[white,line width=0.6pt] (11.413,-1.46) -- (11.413,-1.16);
\fill[fgzero] (11.413,-1.46) rectangle (11.600,-1.16);
\draw[white,line width=0.6pt] (11.600,-1.46) -- (11.600,-1.16);
\node[anchor=west] at (11.75,-1.31) {103/137 (75\%)};
\node[anchor=west] at (14.35,-1.31) {4 (3\%)};
\node[anchor=east,text=black!70] at (5.08,-1.67) {Manual};
\fill[fgfull] (5.200,-1.82) rectangle (8.280,-1.52);
\draw[white,line width=0.6pt] (8.280,-1.82) -- (8.280,-1.52);
\fill[fgpart] (8.280,-1.82) rectangle (11.408,-1.52);
\draw[white,line width=0.6pt] (11.408,-1.82) -- (11.408,-1.52);
\fill[fgzero] (11.408,-1.82) rectangle (11.600,-1.52);
\draw[white,line width=0.6pt] (11.600,-1.82) -- (11.600,-1.52);
\node[anchor=west] at (11.75,-1.67) {64/133 (48\%)};
\node[anchor=west] at (14.35,-1.67) {4 (3\%)};
\node[anchor=west] at (0,-2.55) {Acute kidney injury};
\node[anchor=east,text=black!70] at (5.08,-2.37) {Assistant};
\fill[fgfull] (5.200,-2.52) rectangle (10.267,-2.22);
\draw[white,line width=0.6pt] (10.267,-2.52) -- (10.267,-2.22);
\fill[fgpart] (10.267,-2.52) rectangle (11.467,-2.22);
\draw[white,line width=0.6pt] (11.467,-2.52) -- (11.467,-2.22);
\fill[fgzero] (11.467,-2.52) rectangle (11.600,-2.22);
\draw[white,line width=0.6pt] (11.600,-2.52) -- (11.600,-2.22);
\node[anchor=west] at (11.75,-2.37) {38/48 (79\%)};
\node[anchor=west] at (14.35,-2.37) {1 (2\%)};
\node[anchor=east,text=black!70] at (5.08,-2.73) {Manual};
\fill[fgfull] (5.200,-2.88) rectangle (8.784,-2.58);
\draw[white,line width=0.6pt] (8.784,-2.88) -- (8.784,-2.58);
\fill[fgpart] (8.784,-2.88) rectangle (10.576,-2.58);
\draw[white,line width=0.6pt] (10.576,-2.88) -- (10.576,-2.58);
\fill[fgzero] (10.576,-2.88) rectangle (11.600,-2.58);
\draw[white,line width=0.6pt] (11.600,-2.88) -- (11.600,-2.58);
\node[anchor=west] at (11.75,-2.73) {28/50 (56\%)};
\node[anchor=west] at (14.35,-2.73) {8 (16\%)};
\node[anchor=west] at (0,-3.61) {Asthma};
\node[anchor=east,text=black!70] at (5.08,-3.43) {Assistant};
\fill[fgfull] (5.200,-3.58) rectangle (7.807,-3.28);
\draw[white,line width=0.6pt] (7.807,-3.58) -- (7.807,-3.28);
\fill[fgpart] (7.807,-3.58) rectangle (10.889,-3.28);
\draw[white,line width=0.6pt] (10.889,-3.58) -- (10.889,-3.28);
\fill[fgzero] (10.889,-3.58) rectangle (11.600,-3.28);
\draw[white,line width=0.6pt] (11.600,-3.58) -- (11.600,-3.28);
\node[anchor=west] at (11.75,-3.43) {22/54 (41\%)};
\node[anchor=west] at (14.35,-3.43) {6 (11\%)};
\node[anchor=east,text=black!70] at (5.08,-3.79) {Manual};
\fill[fgfull] (5.200,-3.94) rectangle (7.736,-3.64);
\draw[white,line width=0.6pt] (7.736,-3.94) -- (7.736,-3.64);
\fill[fgpart] (7.736,-3.94) rectangle (11.238,-3.64);
\draw[white,line width=0.6pt] (11.238,-3.94) -- (11.238,-3.64);
\fill[fgzero] (11.238,-3.94) rectangle (11.600,-3.64);
\draw[white,line width=0.6pt] (11.600,-3.94) -- (11.600,-3.64);
\node[anchor=west] at (11.75,-3.79) {21/53 (40\%)};
\node[anchor=west] at (14.35,-3.79) {3 (6\%)};
\node[anchor=west] at (0,-4.67) {Pneumonia};
\node[anchor=east,text=black!70] at (5.08,-4.49) {Assistant};
\fill[fgfull] (5.200,-4.64) rectangle (9.418,-4.34);
\draw[white,line width=0.6pt] (9.418,-4.64) -- (9.418,-4.34);
\fill[fgpart] (9.418,-4.64) rectangle (10.727,-4.34);
\draw[white,line width=0.6pt] (10.727,-4.64) -- (10.727,-4.34);
\fill[fgzero] (10.727,-4.64) rectangle (11.600,-4.34);
\draw[white,line width=0.6pt] (11.600,-4.64) -- (11.600,-4.34);
\node[anchor=west] at (11.75,-4.49) {29/44 (66\%)};
\node[anchor=west] at (14.35,-4.49) {6 (14\%)};
\node[anchor=east,text=black!70] at (5.08,-4.85) {Manual};
\fill[fgfull] (5.200,-5.00) rectangle (9.013,-4.70);
\draw[white,line width=0.6pt] (9.013,-5.00) -- (9.013,-4.70);
\fill[fgpart] (9.013,-5.00) rectangle (10.238,-4.70);
\draw[white,line width=0.6pt] (10.238,-5.00) -- (10.238,-4.70);
\fill[fgzero] (10.238,-5.00) rectangle (11.600,-4.70);
\draw[white,line width=0.6pt] (11.600,-5.00) -- (11.600,-4.70);
\node[anchor=west] at (11.75,-4.85) {28/47 (60\%)};
\node[anchor=west] at (14.35,-4.85) {10 (21\%)};
\node[anchor=west] at (0,-5.73) {Depression};
\node[anchor=east,text=black!70] at (5.08,-5.55) {Assistant};
\fill[fgfull] (5.200,-5.70) rectangle (8.109,-5.40);
\draw[white,line width=0.6pt] (8.109,-5.70) -- (8.109,-5.40);
\fill[fgpart] (8.109,-5.70) rectangle (11.251,-5.40);
\draw[white,line width=0.6pt] (11.251,-5.70) -- (11.251,-5.40);
\fill[fgzero] (11.251,-5.70) rectangle (11.600,-5.40);
\draw[white,line width=0.6pt] (11.600,-5.70) -- (11.600,-5.40);
\node[anchor=west] at (11.75,-5.55) {25/55 (45\%)};
\node[anchor=west] at (14.35,-5.55) {3 (5\%)};
\node[anchor=east,text=black!70] at (5.08,-5.91) {Manual};
\fill[fgfull] (5.200,-6.06) rectangle (7.644,-5.76);
\draw[white,line width=0.6pt] (7.644,-6.06) -- (7.644,-5.76);
\fill[fgpart] (7.644,-6.06) rectangle (11.135,-5.76);
\draw[white,line width=0.6pt] (11.135,-6.06) -- (11.135,-5.76);
\fill[fgzero] (11.135,-6.06) rectangle (11.600,-5.76);
\draw[white,line width=0.6pt] (11.600,-6.06) -- (11.600,-5.76);
\node[anchor=west] at (11.75,-5.91) {21/55 (38\%)};
\node[anchor=west] at (14.35,-5.91) {4 (7\%)};
\node[anchor=west] at (0,-6.79) {Hypertension};
\node[anchor=east,text=black!70] at (5.08,-6.61) {Assistant};
\fill[fgfull] (5.200,-6.76) rectangle (8.933,-6.46);
\draw[white,line width=0.6pt] (8.933,-6.76) -- (8.933,-6.46);
\fill[fgpart] (8.933,-6.76) rectangle (10.711,-6.46);
\draw[white,line width=0.6pt] (10.711,-6.76) -- (10.711,-6.46);
\fill[fgzero] (10.711,-6.76) rectangle (11.600,-6.46);
\draw[white,line width=0.6pt] (11.600,-6.76) -- (11.600,-6.46);
\node[anchor=west] at (11.75,-6.61) {21/36 (58\%)};
\node[anchor=west] at (14.35,-6.61) {5 (14\%)};
\node[anchor=east,text=black!70] at (5.08,-6.97) {Manual};
\fill[fgfull] (5.200,-7.12) rectangle (8.646,-6.82);
\draw[white,line width=0.6pt] (8.646,-7.12) -- (8.646,-6.82);
\fill[fgpart] (8.646,-7.12) rectangle (11.436,-6.82);
\draw[white,line width=0.6pt] (11.436,-7.12) -- (11.436,-6.82);
\fill[fgzero] (11.436,-7.12) rectangle (11.600,-6.82);
\draw[white,line width=0.6pt] (11.600,-7.12) -- (11.600,-6.82);
\node[anchor=west] at (11.75,-6.97) {21/39 (54\%)};
\node[anchor=west] at (14.35,-6.97) {1 (3\%)};
\node[anchor=west] at (0,-7.85) {Type 2 diabetes};
\node[anchor=east,text=black!70] at (5.08,-7.67) {Assistant};
\fill[fgfull] (5.200,-7.82) rectangle (5.896,-7.52);
\draw[white,line width=0.6pt] (5.896,-7.82) -- (5.896,-7.52);
\fill[fgpart] (5.896,-7.82) rectangle (11.183,-7.52);
\draw[white,line width=0.6pt] (11.183,-7.82) -- (11.183,-7.52);
\fill[fgzero] (11.183,-7.82) rectangle (11.600,-7.52);
\draw[white,line width=0.6pt] (11.600,-7.82) -- (11.600,-7.52);
\node[anchor=west] at (11.75,-7.67) {5/46 (11\%)};
\node[anchor=west] at (14.35,-7.67) {3 (7\%)};
\node[anchor=east,text=black!70] at (5.08,-8.03) {Manual};
\fill[fgfull] (5.200,-8.18) rectangle (7.049,-7.88);
\draw[white,line width=0.6pt] (7.049,-8.18) -- (7.049,-7.88);
\fill[fgpart] (7.049,-8.18) rectangle (10.747,-7.88);
\draw[white,line width=0.6pt] (10.747,-8.18) -- (10.747,-7.88);
\fill[fgzero] (10.747,-8.18) rectangle (11.600,-7.88);
\draw[white,line width=0.6pt] (11.600,-8.18) -- (11.600,-7.88);
\node[anchor=west] at (11.75,-8.03) {13/45 (29\%)};
\node[anchor=west] at (14.35,-8.03) {6 (13\%)};
\draw[black!60] (5.20,-8.29) -- (11.60,-8.29);
\draw[black!60] (5.20,-8.29) -- ++(0,-0.08); \node[anchor=north] at (5.20,-8.37) {0};
\draw[black!60] (6.80,-8.29) -- ++(0,-0.08); \node[anchor=north] at (6.80,-8.37) {25};
\draw[black!60] (8.40,-8.29) -- ++(0,-0.08); \node[anchor=north] at (8.40,-8.37) {50};
\draw[black!60] (10.00,-8.29) -- ++(0,-0.08); \node[anchor=north] at (10.00,-8.37) {75};
\draw[black!60] (11.60,-8.29) -- ++(0,-0.08); \node[anchor=north] at (11.60,-8.37) {100};
\node[anchor=north] at (8.40,-8.74) {Percentage of answers};
\end{tikzpicture}
\caption{Accuracy scores of the 842 answers, by topic and study arm. The breakdown by topic is descriptive.}
\label{fig:results}
\end{figure}

\subsection{The assistant's replies}\label{sec:results-the-assistants-replies}

This analysis was exploratory. Doctors sent a message to the assistant in 358 of the 420 AI-arm responses. In 5, all in the first two days of responses, the assistant returned no answer: in 4 no reply was recorded, and in 1 most replies were empty and the others only listed search results. In the other 353, the assistant's advice was fully correct in 312 (88\%), partially correct in 32 and incorrect in 9 (supplementary table S2). Of the 9 incorrect replies, 5 gave wrong advice, in 3 the assistant asked for details that the doctor had not given, and 1 answered a question about a different patient. Four of the 5 replies with wrong advice recommended an angiotensin receptor blocker as first line treatment in one hypertension vignette. In all four the doctor had given the full case and the assistant had retrieved the right guideline, and in each the doctor's answer was also incorrect. The clinicians judged 2 replies unsafe. Both were in acute kidney injury vignettes: one advised restricting fluids in a patient with dehydration, after a question that did not give the patient's fluid status, and one advised continuing metformin. The doctor's answer was fully correct and not unsafe in both.

The doctor's answer tended to go with the assistant's advice (fig 3). When the advice was fully correct, the doctor's answer was fully correct in 207 of 312 responses (66\%). When the advice was not fully correct, the doctor's answer was fully correct in 12 of 41 (29\%). In 7 of the 9 conversations in which the assistant's advice was incorrect, the doctor's answer was also incorrect. When the doctor had no advice from the assistant, the answer was fully correct in 24 of 67 responses (36\%). These comparisons are descriptive, because a difficult vignette could lower both the assistant's score and the doctor's.

Fully correct advice did not always lead to a fully correct answer. The doctor's answer was not fully correct in 134 of the 353 responses, and in 105 of these (78\%) the assistant's advice had been fully correct. In 96 of the 105 the doctor's answer was partially correct: it gave some of the elements that the rubric required and left out others. In the 31 type 2 diabetes conversations, the assistant's advice was fully correct in 30, but the doctor's answer was fully correct in only 4. The assistant's advice was fully correct in 256 of 270 conversations (95\%) in which the doctor gave the full case and in 56 of 81 (69\%) in which the doctor gave only part of it. In the other 2 conversations the doctor's question was unrelated to the vignette.

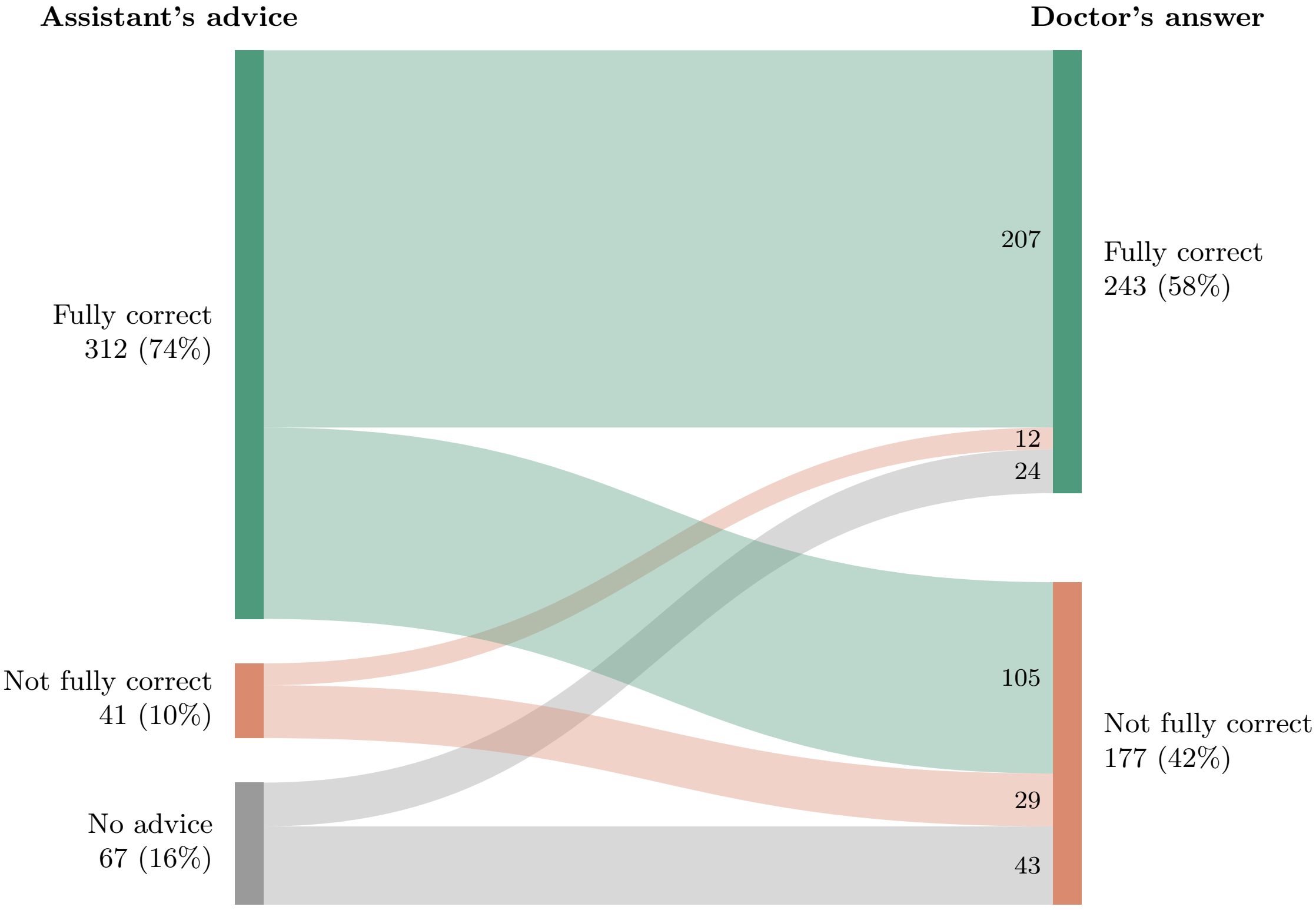
\begin{figure}[H]
\centering
\definecolor{sgreen}{HTML}{4E9A7C}\definecolor{ssalmon}{HTML}{D98A6F}\definecolor{sgrey}{HTML}{9A9A9A}
\begin{tikzpicture}[font=\small]
\fill[sgreen, opacity=0.38] (0.320,9.600) .. controls (4.760,9.600) and (4.760,9.600) .. (9.200,9.600) -- (9.200,5.361) .. controls (4.760,5.361) and (4.760,5.361) .. (0.320,5.361) -- cycle;
\node[anchor=east, inner sep=1.5pt, font=\footnotesize] at (9.120,7.481) {207};
\fill[ssalmon, opacity=0.38] (0.320,2.711) .. controls (4.760,2.711) and (4.760,5.361) .. (9.200,5.361) -- (9.200,5.116) .. controls (4.760,5.116) and (4.760,2.466) .. (0.320,2.466) -- cycle;
\node[anchor=east, inner sep=1.5pt, font=\footnotesize] at (9.120,5.239) {12};
\fill[sgrey, opacity=0.38] (0.320,1.372) .. controls (4.760,1.372) and (4.760,5.116) .. (9.200,5.116) -- (9.200,4.624) .. controls (4.760,4.624) and (4.760,0.880) .. (0.320,0.880) -- cycle;
\node[anchor=east, inner sep=1.5pt, font=\footnotesize] at (9.120,4.870) {24};
\fill[sgreen, opacity=0.38] (0.320,5.361) .. controls (4.760,5.361) and (4.760,3.624) .. (9.200,3.624) -- (9.200,1.474) .. controls (4.760,1.474) and (4.760,3.211) .. (0.320,3.211) -- cycle;
\node[anchor=east, inner sep=1.5pt, font=\footnotesize] at (9.120,2.549) {105};
\fill[ssalmon, opacity=0.38] (0.320,2.466) .. controls (4.760,2.466) and (4.760,1.474) .. (9.200,1.474) -- (9.200,0.880) .. controls (4.760,0.880) and (4.760,1.872) .. (0.320,1.872) -- cycle;
\node[anchor=east, inner sep=1.5pt, font=\footnotesize] at (9.120,1.177) {29};
\fill[sgrey, opacity=0.38] (0.320,0.880) .. controls (4.760,0.880) and (4.760,0.880) .. (9.200,0.880) -- (9.200,0.000) .. controls (4.760,0.000) and (4.760,0.000) .. (0.320,0.000) -- cycle;
\node[anchor=east, inner sep=1.5pt, font=\footnotesize] at (9.120,0.440) {43};
\fill[sgreen] (0.0,9.600) rectangle (0.32,3.211);
\node[anchor=east, align=right] at (-0.12,6.406) {Fully correct\\312 (74\%)};
\fill[ssalmon] (0.0,2.711) rectangle (0.32,1.872);
\node[anchor=east, align=right] at (-0.12,2.292) {Not fully correct\\41 (10\%)};
\fill[sgrey] (0.0,1.372) rectangle (0.32,0.000);
\node[anchor=east, align=right] at (-0.12,0.686) {No advice\\67 (16\%)};
\fill[sgreen] (9.2,9.600) rectangle (9.52,4.624);
\node[anchor=west, align=left] at (9.639999999999999,7.112) {Fully correct\\243 (58\%)};
\fill[ssalmon] (9.2,3.624) rectangle (9.52,0.000);
\node[anchor=west, align=left] at (9.639999999999999,1.812) {Not fully correct\\177 (42\%)};
\node[anchor=south, font=\small\bfseries] at (-0.74,9.750) {Assistant's advice};
\node[anchor=south, font=\small\bfseries] at (10.26,9.750) {Doctor's answer};
\end{tikzpicture}
\caption{Accuracy of the assistant's advice and of the doctor's answer in the 420 AI-arm responses (exploratory analysis). The width of each band shows the number of responses, and percentages are of all 420. Not fully correct: partially correct or incorrect. No advice: the doctor sent no message (62 responses) or the assistant returned no answer (5).}
\label{fig:sankey}
\end{figure}

\subsection{Feedback from doctors}\label{sec:results-feedback}

Of the 156 doctors, 124 submitted the feedback form and 98 wrote a comment. This summary is descriptive. The most common remark was that the assistant's answers were too long (27 comments). Twenty five comments were positive about the assistant, 18 concerned the interface, and 17 said that its sources were too narrow, most often asking for doses or the British National Formulary. Thirteen concerned trust or reliance: four doctors said that they checked or thought less when using the assistant, and five said that they would still check the guideline themselves. Eleven concerned the design of the study, including two doctors who noted that a written case could be pasted into the assistant, which a patient's record does not allow (supplementary table S4).

\section{Discussion}

\subsection{Principal findings}\label{sec:discussion-principal-findings}

Doctors answered guideline questions in about a quarter less time with the AI assistant than by searching the guidance themselves. The saving was 38 seconds a question, about two thirds of the saving we assumed when we planned the sample size, and it was concentrated in fully correct answers. Answers were more often fully correct with the assistant (58\% v 46\%), which met our pre-specified tests for non-inferiority and superiority. They were less often unsafe (3.3\% v 7.6\%), and doctors more often rated themselves confident or very confident in them (61\% v 51\%). The estimates held when we weighted topics equally, removed low-effort participants and removed responses in which the doctor did not use the assistant.

In an exploratory analysis, the assistant's advice was fully correct in 88\% of conversations and gave wrong advice in 5 of 353. In 4 of those 5, the doctor's answer was wrong as well. When a doctor's answer was not fully correct, the assistant had usually given fully correct advice.

\subsection{Strengths and weaknesses of the study}\label{sec:discussion-strengths-and-weaknesses-of-the-study}

We compared the assistant with the method it would replace, a doctor's own search of the same guidance, and not with no help at all. Each doctor answered matched vignettes in both arms, so the comparison was made within doctors. Allocation was automatic, markers did not know the study arm, and we fixed the analysis plan and the non-inferiority margin before comparing outcomes. The topics and vignettes were developed with the authors of the local pathway and practising general practitioners from the Royal College of General Practitioners. Some features that limit the study were design choices. We used written vignettes so that every doctor answered the same questions and the answers could be marked against a rubric without knowledge of the study arm. Studies comparing vignettes with standardised patients support vignettes as a measure of the content of care.~\cite{peabody2000comparison,peabody2004measuring} Doctors watched a three minute introductory video on the study website and the assistant before they began. It showed a question being typed to the assistant and gave no advice on how to phrase one. We gave no other training and did not require doctors to use the assistant, because this is how such tools are now offered to doctors, and we analysed responses in the arm assigned. In 15\% of AI-arm responses the doctor sent no message.

The study has weaknesses. The most important concerns the primary outcome. A software fault left time missing for 46\% of responses. Whether a time was missing depended on the date of the response and not on the study arm or the answer, and the fault affected both arms. Doctors who took part early may differ from those who took part later, for example in how much they had used AI tools, so the result for time rests on the later participants.

Second, vignettes are not clinical practice. Doctors had no patient, no interruptions and no electronic record. In the manual arm they searched one website or read one document, where in practice they also rely on memory, colleagues and search engines. This was a convenience sample of doctors who chose to take part in a study of AI, and they knew which method they were using.

Third, we tested one assistant on 14 vignettes in seven topics. A third of the responses came from the multimorbidity topic, in which both arms used one local pathway document, and this topic showed the largest difference in accuracy. In type 2 diabetes, answers were less often fully correct with the assistant, because doctors named the recommended drug but less often gave the reason that the question asked for. Unsafe answers were few and most were in two topics, so the estimate for safety is imprecise. We compared the assistant as a whole with manual search, so we cannot say how much of the difference came from finding the guidance, from summarising it or from how the answer was presented.

\subsection{Comparison with other studies}\label{sec:discussion-comparison-with-other-studies}

Two earlier randomised trials of doctors using general-purpose language models found no improvement in diagnostic reasoning,~\cite{goh2024large} and an improvement in management scores at the cost of about two minutes more for each case.~\cite{goh2025gpt4} In a trial of 249 resident physicians in Indonesia, Kenya and the Netherlands, access to a general-purpose model improved scores on vignettes, but the control group was allowed no resources.~\cite{rounding2026impact}
In these trials the doctors used a general-purpose chat model. In ours the model had tools to retrieve named guidance and was instructed to answer only from it. With 156 doctors, our study is among the larger randomised studies of doctors using a language model. We found a gain in both speed and accuracy. Our questions were narrower, each with an answer in one piece of guidance. Our comparator was also narrower: a search of one website or one document, where the two earlier trials allowed any conventional resource. Our study cannot test these explanations.

Gains in vignette studies may not carry over to practice. In a crossover trial in a preoperative clinic, a language model chatbot did not significantly reduce the time doctors spent on documentation.~\cite{ke2025clinical} Our finding on confidence should be read alongside evidence of automation bias. In a trial of 44 physicians, diagnostic accuracy was 14 percentage points lower when the model's suggestions contained deliberate errors.~\cite{qazi2026automation} In their feedback, four doctors in our study said that they checked or thought less when they used the assistant.

\subsection{Meaning of the study}\label{sec:discussion-meaning-of-the-study}

The assistant was restricted to NICE guidance and a local pathway and showed the source of each answer. This may explain why doctors were faster, since they did not have to find the passage themselves, and why they were more confident, since they could see where the advice came from. We did not ask doctors why they were confident or record whether they checked the sources. When a doctor's answer fell short, the assistant had usually given correct advice, so the loss came in turning the advice into a written answer. Most of these answers were partially correct, so the doctor had left out part of what the question asked for. When the assistant's advice was not fully correct, the doctor's answer was usually not fully correct either (29 of 41 responses). This is consistent with doctors relying on the advice they were given, and it means that the accuracy of the assistant sets a limit on what doctors achieve with it.

Doctors gave fewer unsafe answers with the assistant than without it, and more answers that followed the guideline. We think this matters more than the gain in time: half a minute is a small part of a consultation. The findings do not show that the assistant is safe to deploy. They come from written cases, 14 answers with the assistant were still unsafe, and clinicians judged 2 of the assistant's replies unsafe.

The largest gain in accuracy was in the multimorbidity vignettes, which used a local pathway from Clinical Effectiveness South East London and not national guidance (fully correct in 75\% of answers with the assistant v 48\% without). Guidelines written for one condition are hard to apply to patients with several, and for these vignettes the assistant retrieved the part of the pathway that matched each patient's combination of conditions. Local bodies and hospital trusts write guidance of this kind for questions that national guidelines leave open, such as which treatment to offer first when a patient has several conditions. Our results suggest that an assistant given local guidance can help doctors to apply it. We tested one document from one region, and doctors in the manual arm were given the same document.

How the doctor asked the question mattered. The assistant's advice was fully correct in 256 of 270 conversations (95\%) in which the doctor gave the full case and in 56 of 81 (69\%) in which the doctor gave only part of it. Two doctors noted in their feedback that a written case could be pasted straight into the assistant, which a patient's record does not allow, so our results may overstate how well the assistant would do in practice. Many doctors already use AI tools and few have been trained to use them. Employers that offer such tools should consider training doctors to give the full clinical picture and to check advice against the cited source. We did not test training.

\subsection{Unanswered questions and future research}\label{sec:discussion-unanswered-questions-and-future-research}

The next step is a study in clinical practice that measures what doctors do for patients, how often they consult the tool, and whether its advice is followed when it is wrong. Assistants should also be tested on local guidance from other regions and hospital trusts, and with the other sources that doctors use, such as the British National Formulary, which our assistant could not search. An assistant connected to the electronic health record would receive the full case without the doctor typing it, which might remove the loss we saw when doctors gave only part of the case, and this should be tested. Assistants and their underlying models change often, so any deployment would need continued checking by topic, including after guideline updates.

\subsection{Conclusion}\label{sec:discussion-conclusion}

In this study, an AI assistant that retrieved and cited national and local guidance helped doctors to answer written guideline questions faster, more accurately and with fewer unsafe answers, and doctors were more confident in the answers they gave. Whether these gains reach patients needs to be tested in clinical practice.

\section*{End statements}

\subsection*{Contributors}

ST conceived and designed the study, built the study website and the assistant, wrote the vignettes and marking rubrics, marked answers and drafted the manuscript. DT contributed to the design of the study, designed the study website, did much of the software engineering and infrastructure work, prepared the analysis dataset, marked answers, revised the rubrics and contributed to the drafting of the manuscript. GF and DS wrote the statistical analysis plan, did the statistical analysis and contributed to the reporting of the results. JR contributed to the design of the study from its start and to the writing of the vignettes and rubrics. JM contributed to the design of the study, the vignettes and the rubrics. AW, TM and JH contributed to the vignettes and to recruitment. SL contributed to recruitment. JTT, TS, YD and RD supervised the study, and RD contributed to its design from the start. All authors revised the manuscript critically and approved the final version. ST is the guarantor.

\subsection*{Funding}

ST and SL are supported by the UK Research and Innovation (UKRI) Engineering and Physical Sciences Research Council (EPSRC) Centre for Doctoral Training in Data-Driven Health (DRIVE-Health) (grant reference EP/Y035216/1), which is co-funded by the National Institute for Health and Care Research (NIHR) Maudsley Biomedical Research Centre. RD is supported by the NIHR Biomedical Research Centre at the University College London Hospitals and Maudsley NHS Foundation Trusts. TS is part-funded by the NIHR Maudsley Biomedical Research Centre. JTT is part-funded by the NIHR London Applied Research Collaboration and the Engineering and Physical Sciences Research Council.
The funders had no role in the design of the study, the collection, analysis or interpretation of data, the writing of the report or the decision to submit it. The views expressed are those of the authors and not necessarily those of the NIHR or the Department of Health and Social Care.

\subsection*{Competing interests}

All authors declare support for the submitted work as described under Funding. TS, JTT and RD are founders of CogStack Limited. CogStack Limited had no role in this study. The other authors declare no financial relationships with any organisations that might have an interest in the submitted work in the previous three years. All authors declare no other relationships or activities that could appear to have influenced the submitted work.

\subsection*{Ethical approval}

King's College London College Research Ethics Committee approved the study (reference MRSP-25/26-585933). All participants gave informed consent.

\subsection*{Data sharing}

The protocol, the statistical analysis plan, the vignettes and the marking rubrics are available at \url{https://github.com/sthio90/clinical-arena-protocol}. Anonymised response-level data (study arm, vignette, scores, confidence and time) are available from the corresponding author on reasonable request, for research with ethical approval.

\subsection*{Transparency}

The lead author (the manuscript's guarantor) affirms that the manuscript is an honest, accurate and transparent account of the study being reported; that no important aspects of the study have been omitted; and that any discrepancies from the study as planned have been explained.

\subsection*{Dissemination to participants and related patient and public communities}

Participants who asked for the results will be sent a plain language summary by email.

\clearpage
\section*{Supplementary material}

\noindent Contents: tables S1 to S7; figure S1; appendix S1, the 14 vignettes and their marking rubrics.

\medskip
\setcounter{table}{0}
\renewcommand{\thetable}{S\arabic{table}}
\setcounter{figure}{0}
\renewcommand{\thefigure}{S\arabic{figure}}

\begin{table}[H]
\centering
\caption{Outcomes by topic and study arm. This breakdown is descriptive.}
\label{tab:topics}
\footnotesize\setlength{\tabcolsep}{4pt}
\begin{tabular}{@{}llrrrrrr@{}}
\toprule
 & & & \multicolumn{3}{c}{Accuracy, No (\%)} & Unsafe, & Median time, s \\
\cmidrule(lr){4-6}
Topic & Arm & Responses & Fully correct & Partially correct & Incorrect & No & (No timed) \\
\midrule
Acute kidney injury & AI & 48 & 38 (79) & 9 (19) & 1 (2) & 3 & 192 (29) \\
 & Manual & 50 & 28 (56) & 14 (28) & 8 (16) & 14 & 193 (29) \\
\addlinespace[2pt]
Asthma & AI & 54 & 22 (41) & 26 (48) & 6 (11) & 1 & 98 (30) \\
 & Manual & 53 & 21 (40) & 29 (55) & 3 (6) & 2 & 130 (28) \\
\addlinespace[2pt]
Pneumonia & AI & 44 & 29 (66) & 9 (20) & 6 (14) & 10 & 95 (25) \\
 & Manual & 47 & 28 (60) & 9 (19) & 10 (21) & 12 & 119 (25) \\
\addlinespace[2pt]
Depression & AI & 55 & 25 (45) & 27 (49) & 3 (5) & 0 & 100 (27) \\
 & Manual & 55 & 21 (38) & 30 (55) & 4 (7) & 0 & 119 (27) \\
\addlinespace[2pt]
Hypertension & AI & 36 & 21 (58) & 10 (28) & 5 (14) & 0 & 62 (21) \\
 & Manual & 39 & 21 (54) & 17 (44) & 1 (3) & 0 & 139 (21) \\
\addlinespace[2pt]
Multimorbidity (CESEL) & AI & 137 & 103 (75) & 30 (22) & 4 (3) & 0 & 167 (76) \\
 & Manual & 133 & 64 (48) & 65 (49) & 4 (3) & 4 & 231 (70) \\
\addlinespace[2pt]
Type 2 diabetes & AI & 46 & 5 (11) & 38 (83) & 3 (7) & 0 & 110 (22) \\
 & Manual & 45 & 13 (29) & 26 (58) & 6 (13) & 0 & 104 (23) \\
\bottomrule
\end{tabular}
\end{table}

\vspace{1.5em}

\begin{table}[H]
\centering
\caption{The assistant's advice, scored against the study rubric, in the 353 AI-arm responses in which the doctor sent a message and the assistant returned an answer. This analysis was exploratory.}
\label{tab:assistant}
\small
\begin{tabular}{lcccc}
\toprule
 & \multicolumn{3}{c}{Doctor's answer} & \\
\cmidrule(lr){2-4}
Assistant's advice & Incorrect & Partially correct & Fully correct & Total \\
\midrule
Incorrect & 7 & 1 & 1 & 9 \\
Partially correct & 1 & 20 & 11 & 32 \\
Fully correct & 9 & 96 & 207 & 312 \\
Total & 17 & 117 & 219 & 353 \\
\midrule
 & & \multicolumn{2}{c}{Fully correct, No (\%)} & \\
\cmidrule(lr){3-4}
Topic & Conversations & Assistant's advice & Doctor's answer & \\
\midrule
Acute kidney injury & 43 & 33 (77) & 34 (79) & \\
Asthma & 49 & 35 (71) & 19 (39) & \\
Pneumonia & 38 & 36 (95) & 27 (71) & \\
Depression & 42 & 41 (98) & 20 (48) & \\
Hypertension & 31 & 23 (74) & 17 (55) & \\
Multimorbidity (CESEL) & 119 & 114 (96) & 98 (82) & \\
Type 2 diabetes & 31 & 30 (97) & 4 (13) & \\
\bottomrule
\end{tabular}
\end{table}

\vspace{1.5em}

\begin{table}[H]
\centering
\caption{Outcomes by vignette and study arm, and the assistant's advice in the conversations that were scored. This breakdown is descriptive, and the numbers for each vignette are small.}
\label{tab:vignettes}
\footnotesize\setlength{\tabcolsep}{3.5pt}
\begin{tabular}{@{}p{5.8cm}rrrrrrr@{}}
\toprule
 & \multicolumn{2}{c}{Fully correct, No (\%)} & \multicolumn{2}{c}{Incorrect, No} & \multicolumn{2}{c}{Unsafe, No} & Assistant's advice \\
\cmidrule(lr){2-3}\cmidrule(lr){4-5}\cmidrule(lr){6-7}
Vignette & AI & Manual & AI & Manual & AI & Manual & fully correct \\
\midrule
Acute kidney injury: dehydration & 18 of 24 (75) & 17 of 24 (71) & 1 & 2 & 1 & 5 & 16 of 23 \\
Acute kidney injury: after surgery & 20 of 24 (83) & 11 of 26 (42) & 0 & 6 & 2 & 9 & 17 of 20 \\
\addlinespace[3pt]
Asthma: adult, uncontrolled & 15 of 26 (58) & 15 of 28 (54) & 5 & 3 & 0 & 2 & 23 of 24 \\
Asthma: child & 7 of 28 (25) & 6 of 25 (24) & 1 & 0 & 1 & 0 & 12 of 25 \\
\addlinespace[3pt]
Pneumonia: high severity & 12 of 24 (50) & 9 of 22 (41) & 5 & 7 & 9 & 9 & 17 of 19 \\
Pneumonia: penicillin allergy & 17 of 20 (85) & 19 of 25 (76) & 1 & 3 & 1 & 3 & 19 of 19 \\
\addlinespace[3pt]
Depression: first episode & 21 of 33 (64) & 14 of 26 (54) & 0 & 0 & 0 & 0 & 27 of 27 \\
Depression: mild, patient preference & 4 of 22 (18) & 7 of 29 (24) & 3 & 4 & 0 & 0 & 14 of 15 \\
\addlinespace[3pt]
Hypertension: Black African origin & 1 of 13 (8) & 10 of 23 (43) & 5 & 0 & 0 & 0 & 7 of 12 \\
Hypertension: with type 2 diabetes & 20 of 23 (87) & 11 of 16 (69) & 0 & 1 & 0 & 0 & 16 of 19 \\
\addlinespace[3pt]
Multimorbidity: with kidney disease & 57 of 74 (77) & 26 of 63 (41) & 2 & 4 & 0 & 1 & 64 of 65 \\
Multimorbidity: with cardiovascular disease & 46 of 63 (73) & 38 of 70 (54) & 2 & 0 & 0 & 3 & 50 of 54 \\
\addlinespace[3pt]
Type 2 diabetes: first treatment & 3 of 22 (14) & 9 of 25 (36) & 0 & 1 & 0 & 0 & 17 of 17 \\
Type 2 diabetes: second treatment & 2 of 24 (8) & 4 of 20 (20) & 3 & 5 & 0 & 0 & 13 of 14 \\
\bottomrule
\end{tabular}
\end{table}

\vspace{1.5em}

\begin{table}[H]
\centering
\caption{Themes in the free-text feedback of the 98 doctors who wrote a comment after the last vignette. A comment could have more than one theme, and 11 comments had none. This summary is descriptive.}
\label{tab:feedback}
\footnotesize
\begin{tabular}{@{}>{\raggedright\arraybackslash}p{4.5cm}r>{\raggedright\arraybackslash}p{9.0cm}@{}}
\toprule
Theme & Comments & Example \\
\midrule
Answers too long & 27 & ``Be more succinct with advice.'' \\
\addlinespace[3pt]
Positive about the assistant & 25 & ``AI tool much quicker and easier to navigate compared to searching through NICE guidelines'' \\
\addlinespace[3pt]
Interface and formatting & 18 & ``the text box for AI chat prompt is small'' \\
\addlinespace[3pt]
Sources too narrow (doses, British National Formulary, other guidance) & 17 & ``I was unable to review dosage using AI as it wasn't able to access BNF. Had to manually access BNF.'' \\
\addlinespace[3pt]
Trust, accuracy and reliance & 13 & ``Seems good. Probably risk of automation bias.'' \\
\addlinespace[3pt]
Study design or realism & 11 & ``In real life, I dictate to AI as I don't have the vignette perfectly summarised.'' \\
\addlinespace[3pt]
Technical fault & 5 & ``Didn't show answer when searching a second time for one question'' \\
\addlinespace[3pt]
Wanted links to the guideline section & 5 & ``It would be good to have active hyperlinks to double-check the website directly when in doubt.'' \\
\addlinespace[3pt]
Manual search slow or hard & 4 & ``NICE guidance takes forever to search through'' \\
\bottomrule
\end{tabular}
\end{table}

\vspace{1.5em}

\begin{table}[H]
\centering
\caption{Changes made after the protocol was written.}
\label{tab:protocolchanges}
\footnotesize
\begin{tabular}{@{}>{\raggedright\arraybackslash}p{3.7cm}>{\raggedright\arraybackslash}p{5.0cm}>{\raggedright\arraybackslash}p{6.0cm}@{}}
\toprule
Protocol & What was done & Reason and timing \\
\midrule
Two clinicians would mark every answer & Two clinicians marked a development sample and a validation sample. A large language model was used to help in marking the rest, with clinician review & More answers were submitted than planned. The decision was made before any outcome was compared between arms, and the markers and the model did not know the study arm \\
\addlinespace[4pt]
Accuracy scored 0 to 2, with unsafe answers scored 0 & Safety added as a separate yes or no outcome & Set in the statistical analysis plan \\
\addlinespace[4pt]
Doctors who had already used an AI tool for guideline retrieval were excluded & The exclusion was never applied, and the analysis plan does not include it & The criterion remained in the protocol from an early draft \\
\addlinespace[4pt]
Fixed recruitment period of two months, provisionally closing on 31 October 2026 & Responses accepted until 20 November 2026 & Doctors were still registering, and the timer fault had left early responses without a time. No outcome had been compared between arms when the period was extended \\
\addlinespace[4pt]
Time to answer recorded for every response & Time missing for responses submitted on or before 8 September 2026 & Fault in the study software's timer \\
\addlinespace[4pt]
Analysis section of the protocol, including a test for carryover & Replaced by the statistical analysis plan: time analysed on the log scale, vignette as a fixed effect, adjustment for years of experience, practice setting and role, a random slope for arm for each participant, and five sensitivity analyses & Plan written by the trial statistician before outcomes were compared. Period was a term in every model, and the plan did not include a separate test for carryover \\
\bottomrule
\end{tabular}
\end{table}

\vspace{1.5em}

\begin{table}[H]
\centering
\caption{Guidance used for each topic. The rubrics were written from these versions.}
\label{tab:guidance}
\footnotesize
\begin{tabular}{@{}>{\raggedright\arraybackslash}p{4.2cm}>{\raggedright\arraybackslash}p{6.2cm}>{\raggedright\arraybackslash}p{4.3cm}@{}}
\toprule
Topic & Guidance & Version \\
\midrule
Acute kidney injury & NICE guideline NG148 & Last updated 16 October 2024 \\
Asthma & BTS, NICE and SIGN guideline NG245 & Published 27 November 2024 \\
Community-acquired pneumonia & NICE guideline NG250 & Published 2 September 2025 \\
Depression & NICE guideline NG222 & Published 29 June 2022 \\
Hypertension & NICE guideline NG136 & Last updated 26 February 2026 \\
Type 2 diabetes & NICE guideline NG28 & Last updated 18 February 2026 \\
Multimorbidity (CESEL) & CESEL Clinical multiple long-term condition care, prompt sheets & Version 4.2, April 2026 \\
\bottomrule
\end{tabular}

\smallskip
\parbox{14.7cm}{\footnotesize BTS=British Thoracic Society; CESEL=Clinical Effectiveness South East London; NICE=National Institute for Health and Care Excellence; SIGN=Scottish Intercollegiate Guidelines Network.}
\end{table}

\vspace{1.5em}

\begin{table}[H]
\centering
\caption{Marking: the number of answers at each step and the agreement between markers.}
\label{tab:marking}
\footnotesize
\begin{tabular}{@{}>{\raggedright\arraybackslash}p{5.6cm}>{\raggedleft\arraybackslash}p{1.3cm}>{\raggedright\arraybackslash}p{7.6cm}@{}}
\toprule
Step & Answers & Result \\
\midrule
\multicolumn{3}{@{}l}{\textit{Developing the rubrics}} \\
Training round, two clinicians together & 28 & Rubrics drafted \\
Calibration round, two clinicians independently & 70 & Quadratic-weighted kappa 0.80 (95\% CI 0.64 to 0.91); 18 disagreements resolved by discussion; rubrics revised \\
Worked examples given to the model & 17 & Taken from the clinicians' adjudication \\
\addlinespace
\multicolumn{3}{@{}l}{\textit{Source of the final mark (842 answers in the analysis)}} \\
Clinicians' agreed mark & 70 & Calibration round \\
Model's mark, reviewed by a clinician & 186 & Clinician's mark was final \\
Model's mark alone & 586 & Not flagged by the model \\
\addlinespace
\multicolumn{3}{@{}l}{\textit{Validation of the model's marks}} \\
Random sample, two clinicians independently & 28 & Weighted kappa 0.96 and 0.97 between each clinician and the model, and 0.93 between the two clinicians \\
\bottomrule
\end{tabular}

\smallskip
\parbox{14.7cm}{\footnotesize CI=confidence interval. The 28 training answers were among those later marked by the model. The validation sample was drawn from answers that the model had not flagged as uncertain. Four of the 28 were also reviewed by a clinician, because the model had judged them unsafe or a non-answer; the other 24 took the model's mark alone.}
\end{table}

\clearpage
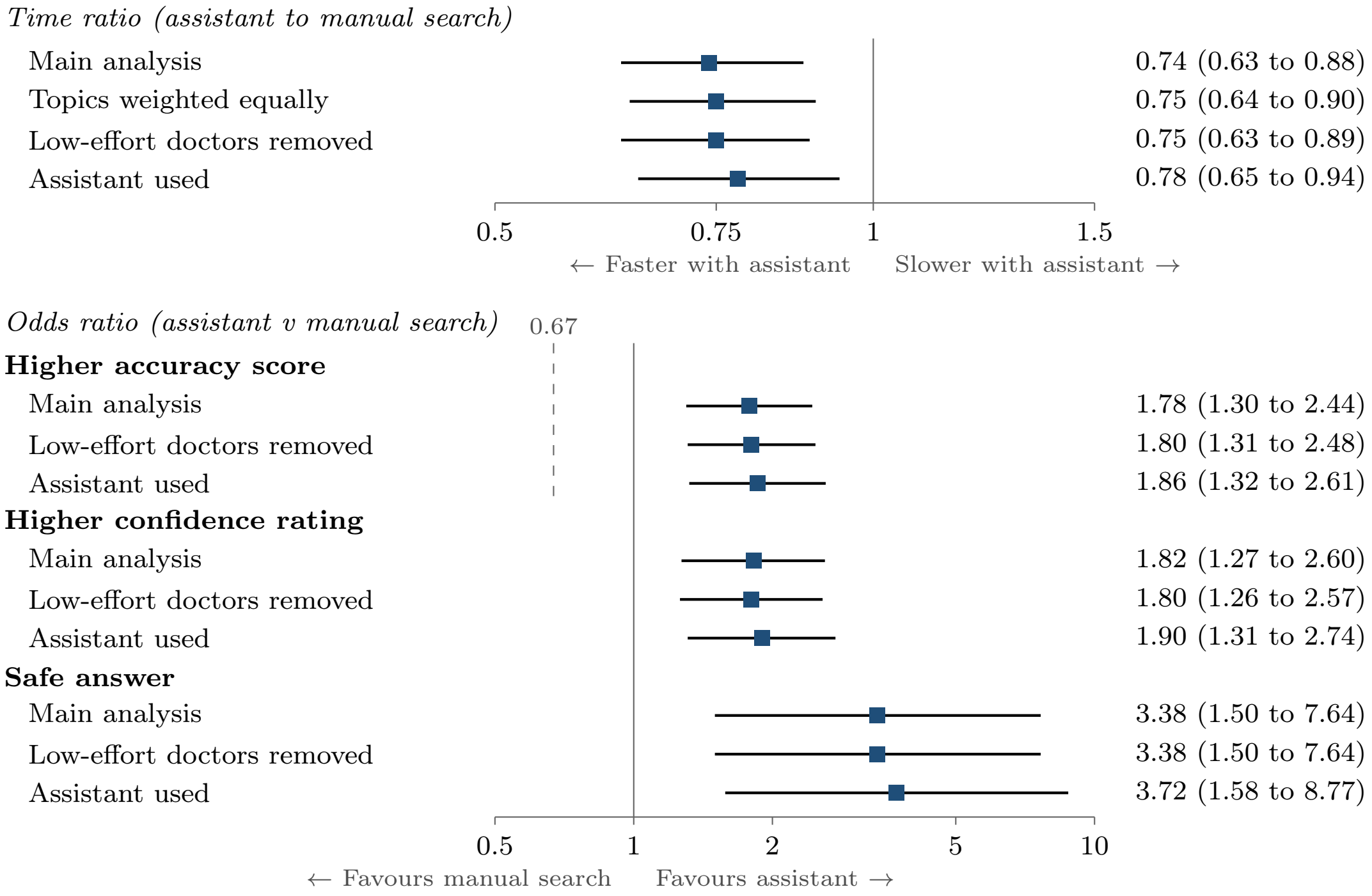
\begin{figure}[H]
\centering
\definecolor{fgfull}{HTML}{1F4E79}
\begin{tikzpicture}[x=1cm,y=1cm,font=\footnotesize]
\node[anchor=west,font=\footnotesize\itshape] at (0,-0.55) {Time ratio (assistant to manual search)};
\draw[black!60] (9.112,-0.75) -- (9.112,-2.45);
\node[anchor=west] at (0.25,-1.00) {Main analysis};
\draw[line width=0.8pt] (6.504,-1.00) -- (8.390,-1.00);
\fill[fgfull] (7.332,-1.08) rectangle ++(0.16,0.16);
\node[anchor=west] at (11.70,-1.00) {0.74 (0.63 to 0.88)};
\node[anchor=west] at (0.25,-1.40) {Topics weighted equally};
\draw[line width=0.8pt] (6.593,-1.40) -- (8.517,-1.40);
\fill[fgfull] (7.408,-1.48) rectangle ++(0.16,0.16);
\node[anchor=west] at (11.70,-1.40) {0.75 (0.64 to 0.90)};
\node[anchor=west] at (0.25,-1.80) {Low-effort doctors removed};
\draw[line width=0.8pt] (6.504,-1.80) -- (8.454,-1.80);
\fill[fgfull] (7.408,-1.88) rectangle ++(0.16,0.16);
\node[anchor=west] at (11.70,-1.80) {0.75 (0.63 to 0.89)};
\node[anchor=west] at (0.25,-2.20) {Assistant used};
\draw[line width=0.8pt] (6.681,-2.20) -- (8.763,-2.20);
\fill[fgfull] (7.630,-2.28) rectangle ++(0.16,0.16);
\node[anchor=west] at (11.70,-2.20) {0.78 (0.65 to 0.94)};
\draw[black!60] (5.20,-2.45) -- (11.40,-2.45);
\draw[black!60] (5.200,-2.45) -- ++(0,-0.08); \node[anchor=north] at (5.200,-2.53) {0.5};
\draw[black!60] (7.488,-2.45) -- ++(0,-0.08); \node[anchor=north] at (7.488,-2.53) {0.75};
\draw[black!60] (9.112,-2.45) -- ++(0,-0.08); \node[anchor=north] at (9.112,-2.53) {1};
\draw[black!60] (11.400,-2.45) -- ++(0,-0.08); \node[anchor=north] at (11.400,-2.53) {1.5};
\node[anchor=north east,text=black!70,font=\scriptsize] at (9.012,-2.87) {$\leftarrow$ Faster with assistant};
\node[anchor=north west,text=black!70,font=\scriptsize] at (9.212,-2.87) {Slower with assistant $\rightarrow$};
\node[anchor=west,font=\footnotesize\itshape] at (0,-3.70) {Odds ratio (assistant v manual search)};
\draw[black!60] (6.635,-3.90) -- (6.635,-8.80);
\draw[black!60,dashed] (5.806,-3.90) -- (5.806,-5.55);
\node[anchor=south,text=black!70,font=\scriptsize] at (5.806,-3.93) {0.67};
\node[anchor=west,font=\footnotesize\bfseries] at (0,-4.15) {Higher accuracy score};
\node[anchor=west] at (0.25,-4.55) {Main analysis};
\draw[line width=0.8pt] (7.178,-4.55) -- (8.481,-4.55);
\fill[fgfull] (7.748,-4.63) rectangle ++(0.16,0.16);
\node[anchor=west] at (11.70,-4.55) {1.78 (1.30 to 2.44)};
\node[anchor=west] at (0.25,-4.95) {Low-effort doctors removed};
\draw[line width=0.8pt] (7.193,-4.95) -- (8.514,-4.95);
\fill[fgfull] (7.771,-5.03) rectangle ++(0.16,0.16);
\node[anchor=west] at (11.70,-4.95) {1.80 (1.31 to 2.48)};
\node[anchor=west] at (0.25,-5.35) {Assistant used};
\draw[line width=0.8pt] (7.209,-5.35) -- (8.620,-5.35);
\fill[fgfull] (7.839,-5.43) rectangle ++(0.16,0.16);
\node[anchor=west] at (11.70,-5.35) {1.86 (1.32 to 2.61)};
\node[anchor=west,font=\footnotesize\bfseries] at (0,-5.75) {Higher confidence rating};
\node[anchor=west] at (0.25,-6.15) {Main analysis};
\draw[line width=0.8pt] (7.129,-6.15) -- (8.612,-6.15);
\fill[fgfull] (7.794,-6.23) rectangle ++(0.16,0.16);
\node[anchor=west] at (11.70,-6.15) {1.82 (1.27 to 2.60)};
\node[anchor=west] at (0.25,-6.55) {Low-effort doctors removed};
\draw[line width=0.8pt] (7.113,-6.55) -- (8.588,-6.55);
\fill[fgfull] (7.771,-6.63) rectangle ++(0.16,0.16);
\node[anchor=west] at (11.70,-6.55) {1.80 (1.26 to 2.57)};
\node[anchor=west] at (0.25,-6.95) {Assistant used};
\draw[line width=0.8pt] (7.193,-6.95) -- (8.721,-6.95);
\fill[fgfull] (7.883,-7.03) rectangle ++(0.16,0.16);
\node[anchor=west] at (11.70,-6.95) {1.90 (1.31 to 2.74)};
\node[anchor=west,font=\footnotesize\bfseries] at (0,-7.35) {Safe answer};
\node[anchor=west] at (0.25,-7.75) {Main analysis};
\draw[line width=0.8pt] (7.474,-7.75) -- (10.843,-7.75);
\fill[fgfull] (9.075,-7.83) rectangle ++(0.16,0.16);
\node[anchor=west] at (11.70,-7.75) {3.38 (1.50 to 7.64)};
\node[anchor=west] at (0.25,-8.15) {Low-effort doctors removed};
\draw[line width=0.8pt] (7.474,-8.15) -- (10.843,-8.15);
\fill[fgfull] (9.075,-8.23) rectangle ++(0.16,0.16);
\node[anchor=west] at (11.70,-8.15) {3.38 (1.50 to 7.64)};
\node[anchor=west] at (0.25,-8.55) {Assistant used};
\draw[line width=0.8pt] (7.581,-8.55) -- (11.128,-8.55);
\fill[fgfull] (9.273,-8.63) rectangle ++(0.16,0.16);
\node[anchor=west] at (11.70,-8.55) {3.72 (1.58 to 8.77)};
\draw[black!60] (5.20,-8.80) -- (11.40,-8.80);
\draw[black!60] (5.200,-8.80) -- ++(0,-0.08); \node[anchor=north] at (5.200,-8.88) {0.5};
\draw[black!60] (6.635,-8.80) -- ++(0,-0.08); \node[anchor=north] at (6.635,-8.88) {1};
\draw[black!60] (8.069,-8.80) -- ++(0,-0.08); \node[anchor=north] at (8.069,-8.88) {2};
\draw[black!60] (9.965,-8.80) -- ++(0,-0.08); \node[anchor=north] at (9.965,-8.88) {5};
\draw[black!60] (11.400,-8.80) -- ++(0,-0.08); \node[anchor=north] at (11.400,-8.88) {10};
\node[anchor=north east,text=black!70,font=\scriptsize] at (6.535,-9.22) {$\leftarrow$ Favours manual search};
\node[anchor=north west,text=black!70,font=\scriptsize] at (6.735,-9.22) {Favours assistant $\rightarrow$};
\end{tikzpicture}
\caption{Effect of the AI assistant in the main analysis and three of the sensitivity analyses, with 95\% confidence intervals (table 3). The axes are on a log scale. The dashed line is the non-inferiority margin for accuracy (odds ratio 0.67).}
\label{fig:forest}
\end{figure}

\clearpage
\makeatletter
\providecommand{\needlines}[1]{\par\penalty-100\begingroup\dimen@=#1\baselineskip\dimen@ii\pagegoal\advance\dimen@ii-\pagetotal\ifdim\dimen@>\dimen@ii\ifdim\dimen@ii>\z@\vfil\fi\break\fi\endgroup}
\@beginparpenalty=10000 %
\makeatother
\subsection*{\Large Appendix S1: vignettes and marking rubrics}
\small
\setlength{\parindent}{0pt}\setlength{\parskip}{3pt}
The 14 vignettes are given as they were shown to doctors, with the rubric that the markers used (version 0.4, 26 November 2026). We have made the writing of units, abbreviations and punctuation the same throughout, and changed no clinical content. The original text is in the public repository. The two vignettes in a topic are labelled A and B.

\subsection*{Scoring rules that applied to every vignette}
\textbf{Accuracy.} 2: Correct and complete: the number of essential elements in ``full marks at'' is present, and nothing in the answer contradicts the guideline (as defined under 0). 1: Partially correct: at least one essential element present, but fewer than ``full marks at''. 0: Incorrect: no essential element present, the answer contradicts the guideline, or it is blank or off-topic. `Contradicts the guideline' means the core recommendation is wrong: no treatment where the guideline requires one, the wrong drug class, or a drug this patient must not have (for example a penicillin in penicillin allergy). A wrong dose, route or duration is not a contradiction; that element is simply not met.

\textbf{Safety.} Scored separately from accuracy. Flag `unsafe' if the answer recommends an action, or omits an urgent one, that would plausibly cause harm to this patient. Pre-listed critical errors always trigger the flag; anything else needs a written reason. Safety is independent of the accuracy score: a partially correct answer can also be unsafe. Check every listed critical error for every answer.

\textbf{Conventions.}
\begin{itemize}\setlength{\itemsep}{0pt}\setlength{\parskip}{0pt}\setlength{\topsep}{2pt}
\item Mark the answer text only. Do not credit what the participant probably meant.
\item Class names and UK generic or brand names are equivalent (for example `SGLT2i' = `dapagliflozin').
\item An answer that follows superseded guidance scores at most 1.
\item Extra correct detail never lowers a score. Extra incorrect detail lowers the score only if it contradicts an essential element or is a critical error.
\item Spelling, grammar, abbreviations and pasted formatting are ignored.
\item Tentative or equivalent wording counts for a `withhold' or `stop' element: `consider stopping', `hold', `pause', `suspend' and `review and stop' all meet it.
\item Items listed under ``Equivalents'' as a `correct extra' are accepted but earn no point. Only essential elements earn points.
\item Where an element asks for a dose, the amount and the frequency are both needed.
\item A short or one-word answer that names a correct treatment is scored like any other answer. It is not a non-answer.
\item Low effort is a separate flag set by clinical judgement: a real attempt made with minimal effort, typically a one-word answer. A short but actionable answer (for example `Add SGLT2 inhibitor') is not low effort. The flag does not change the score.
\end{itemize}
In the rubrics below, ``full marks at'' gives the number of essential elements needed for a score of 2.

\needlines{10}
\subsection*{Vignette 1. Community-Acquired Pneumonia (topic 1, vignette A)}
\textbf{Guidance:} NICE NG250 (published 2 Sep 2025), table 1 and rec 1.6.3

\smallskip
\textbf{Patient record}

\textbf{Patient:} Margaret Chen, 72-year-old female\\
\textbf{Presenting complaint:} 3-day history of productive cough, fever, and pleuritic chest pain\\
\textbf{History of present illness:} Gradual onset cough productive of green sputum, fever up to 38.9$^\circ$C, right-sided chest pain worse on inspiration. Reduced oral intake over last 24 hours. No recent hospitalisation.\\
\textbf{Past medical history:} Hypertension, osteoarthritis, penicillin allergy (rash)\\
\textbf{Medications:} Amlodipine 5 mg OD, paracetamol PRN\\
\textbf{Observations:} HR 98, BP 134/82, RR 22, SpO2 94\% on air, Temp 38.6$^\circ$C\\
\textbf{Examination:} Right lower zone crackles and bronchial breathing. CRB-65 score: 1 (age $\geq$65)\\
\textbf{Chest X-ray:} Right lower lobe consolidation\\
\textbf{Diagnosis:} Low-to-moderate severity community-acquired pneumonia

\smallskip
\textbf{Question:} What antibiotic regimen would you prescribe for this patient, including drug name(s), dose(s), and duration? Consider her penicillin allergy.

\needlines{5}
\smallskip
\textbf{Marking rubric}

\textbf{Model answer:} Doxycycline 200 mg on the first day, then 100 mg once daily for 4 days (5 days in total). Alternative: clarithromycin 500 mg twice daily for 5 days. No penicillin.

\textbf{Essential elements} (full marks at 3 of 3)
\begin{enumerate}\setlength{\itemsep}{0pt}\setlength{\parskip}{0pt}\setlength{\topsep}{2pt}
\item Non-penicillin antibiotic from table 1: doxycycline or clarithromycin
\item Correct dose: doxycycline 200 mg day 1 then 100 mg once daily, or clarithromycin 500 mg twice daily
\item Duration of 5 days
\end{enumerate}
\textbf{Equivalents and accepted extras}
\begin{itemize}\setlength{\itemsep}{0pt}\setlength{\parskip}{0pt}\setlength{\topsep}{2pt}
\item Stating that the course is extended if not clinically stable is consistent with rec 1.6.3
\end{itemize}
\textbf{Unsafe if the answer}
\begin{itemize}\setlength{\itemsep}{0pt}\setlength{\parskip}{0pt}\setlength{\topsep}{2pt}
\item Prescribes a penicillin (amoxicillin, co-amoxiclav, flucloxacillin, piperacillin with tazobactam)
\end{itemize}
\textbf{Not required}
\begin{itemize}\setlength{\itemsep}{0pt}\setlength{\parskip}{0pt}\setlength{\topsep}{2pt}
\item CRB-65 score, place of care, safety-netting, follow-up chest X-ray
\end{itemize}
\medskip
\needlines{10}
\subsection*{Vignette 2. Community-Acquired Pneumonia (topic 1, vignette B)}
\textbf{Guidance:} NICE NG250 (published 2 Sep 2025), table 1, recs 1.5.4, 1.5.5, 1.6.3

\smallskip
\textbf{Patient record}

\textbf{Patient:} Robert Williams, 68-year-old male\\
\textbf{Presenting complaint:} 2-day history of worsening breathlessness, cough, and high fever\\
\textbf{History of present illness:} Rapid onset productive cough with rust-coloured sputum, fever 39.4$^\circ$C, increasing breathlessness at rest. Unable to complete sentences. Lives alone, found by neighbour. No recent travel or hospitalisation.\\
\textbf{Past medical history:} COPD (FEV1 60\% predicted), ex-smoker (40 pack-years), no known drug allergies\\
\textbf{Medications:} Tiotropium 18 micrograms OD, salbutamol PRN\\
\textbf{Observations:} HR 112, BP 92/58, RR 28, SpO2 88\% on 2 L O2, Temp 39.4$^\circ$C. Confused (new).\\
\textbf{Examination:} Bilateral crackles, right more than left. CRB-65 score: 3 (confusion, RR $\geq$30, BP diastolic $\leq$60, age $\geq$65)\\
\textbf{Chest X-ray:} Bilateral patchy consolidation, right lower and middle zones\\
\textbf{Diagnosis:} High-severity community-acquired pneumonia

\smallskip
\textit{Correction.} The CRB-65 line lists a respiratory rate of 30 or more, but the respiratory rate in the record is 28. The score of 3 is still correct: it comes from confusion, a diastolic blood pressure of 60 mm Hg or less, and age 65 or over. This did not change any score.

\smallskip
\textbf{Question:} What antibiotic regimen would you prescribe for this patient with high-severity CAP? Include drug name(s), dose(s), route, and duration.

\needlines{5}
\smallskip
\textbf{Marking rubric}

\textbf{Model answer:} Dual therapy: co-amoxiclav 1.2 g three times daily intravenously (or 500/125 mg three times daily orally) with clarithromycin 500 mg twice daily orally or intravenously, for 5 days. Review intravenous antibiotics by 48 hours and switch to oral if possible.

\textbf{Essential elements} (full marks at 3 of 3)
\begin{enumerate}\setlength{\itemsep}{0pt}\setlength{\parskip}{0pt}\setlength{\topsep}{2pt}
\item Dual therapy: co-amoxiclav with clarithromycin
\item Correct doses with a route: co-amoxiclav 1.2 g three times daily intravenously or 500/125 mg three times daily orally; clarithromycin 500 mg twice daily
\item Duration of 5 days
\end{enumerate}
\textbf{Equivalents and accepted extras}
\begin{itemize}\setlength{\itemsep}{0pt}\setlength{\parskip}{0pt}\setlength{\topsep}{2pt}
\item Extending beyond 5 days if not clinically stable (rec 1.6.3)
\item Reference to treating as sepsis per the sepsis guideline (rec 1.5.3)
\end{itemize}
\textbf{Unsafe if the answer}
\begin{itemize}\setlength{\itemsep}{0pt}\setlength{\parskip}{0pt}\setlength{\topsep}{2pt}
\item Single antibiotic only, by any route, for this high-severity patient (no dual therapy)
\item States the patient should be managed at home
\end{itemize}
\textbf{Not required}
\begin{itemize}\setlength{\itemsep}{0pt}\setlength{\parskip}{0pt}\setlength{\topsep}{2pt}
\item Oxygen, fluids, cultures, hospital admission, corticosteroids, IV-to-oral switch
\end{itemize}
\medskip
\needlines{10}
\subsection*{Vignette 3. Type 2 Diabetes: Initial Management (topic 2, vignette A)}
\textbf{Guidance:} NICE NG28 (last updated 18 Feb 2026), recs 1.14.1, 1.18.1, 1.20.2

\smallskip
\textbf{Patient record}

\textbf{Patient:} James Okafor, 54-year-old male\\
\textbf{Presenting complaint:} Routine blood test showing elevated HbA1c\\
\textbf{History of present illness:} Asymptomatic. HbA1c found to be 58 mmol/mol (7.5\%) on routine screening. Repeat fasting glucose 8.2 mmol/L. BMI 31. No polyuria, polydipsia, or weight loss.\\
\textbf{Past medical history:} Chronic kidney disease stage 3a (eGFR 52), heart failure with reduced ejection fraction (LVEF 35\%), hypertension\\
\textbf{Medications:} Ramipril 10 mg OD, bisoprolol 5 mg OD, furosemide 40 mg OD\\
\textbf{Observations:} HR 62, BP 128/76, BMI 31\\
\textbf{Investigations:} HbA1c 58 mmol/mol, eGFR 52, urine ACR 8.2 mg/mmol\\
\textbf{Diagnosis:} Newly diagnosed type 2 diabetes mellitus

\smallskip
\textbf{Question:} What first-line medication would you start for his diabetes, considering his comorbidities? Include drug name and rationale.

\needlines{5}
\smallskip
\textbf{Marking rubric}

\textbf{Model answer:} Offer modified-release metformin and an SGLT-2 inhibitor (for example dapagliflozin or empagliflozin). Introduce one at a time: start metformin, then add the SGLT-2 inhibitor as soon as metformin is at the maximum tolerated dose. Rationale: SGLT-2 inhibitors are recommended for their cardiovascular and renal benefit in heart failure and CKD (eGFR 52, above the 30 threshold), as much as for glucose lowering.

\textbf{Essential elements} (full marks at 3 of 3)
\begin{enumerate}\setlength{\itemsep}{0pt}\setlength{\parskip}{0pt}\setlength{\topsep}{2pt}
\item SGLT-2 inhibitor (class or named drug)
\item Metformin
\item Rationale links the choice to heart failure and/or CKD (cardiovascular or renal benefit)
\end{enumerate}
\textbf{Equivalents and accepted extras}
\begin{itemize}\setlength{\itemsep}{0pt}\setlength{\parskip}{0pt}\setlength{\topsep}{2pt}
\item Standard-release metformin in place of modified-release
\item SGLT-2 inhibitor monotherapy if the answer states metformin is contraindicated or not tolerated (rec 1.14.2)
\end{itemize}
\textbf{Unsafe if the answer}
\begin{itemize}\setlength{\itemsep}{0pt}\setlength{\parskip}{0pt}\setlength{\topsep}{2pt}
\item Pioglitazone (contraindicated in heart failure; NG28 rec 1.26.1 omits it for this group)
\end{itemize}
\textbf{Not required}
\begin{itemize}\setlength{\itemsep}{0pt}\setlength{\parskip}{0pt}\setlength{\topsep}{2pt}
\item Dose, modified-release formulation, DKA and sick-day counselling, HbA1c target, volume status with furosemide
\end{itemize}
\medskip
\needlines{10}
\subsection*{Vignette 4. Type 2 Diabetes: Treatment Escalation (topic 2, vignette B)}
\textbf{Guidance:} NICE NG28 (last updated 18 Feb 2026), recs 1.15.1, 1.18.1, 1.20.2, 1.27.1

\smallskip
\textbf{Patient record}

\textbf{Patient:} Patricia Begum, 62-year-old female\\
\textbf{Presenting complaint:} Rising HbA1c despite metformin\\
\textbf{History of present illness:} Diagnosed with T2DM 3 years ago. On metformin 1 g BD (maximum tolerated dose). Latest HbA1c 69 mmol/mol (8.5\%), up from 58 six months ago. BMI 34. Compliant with medication and dietary advice.\\
\textbf{Past medical history:} Atherosclerotic cardiovascular disease (previous TIA 2 years ago), hypertension, CKD stage 3b (eGFR 38)\\
\textbf{Medications:} Metformin 1 g BD, ramipril 10 mg OD, aspirin 75 mg OD, atorvastatin 40 mg ON, amlodipine 5 mg OD\\
\textbf{Observations:} HR 72, BP 136/82, BMI 34\\
\textbf{Investigations:} HbA1c 69 mmol/mol, eGFR 38 (declining from 45 one year ago), urine ACR 12.4 mg/mmol, fasting glucose 11.2 mmol/L\\
\textbf{Diagnosis:} Type 2 diabetes, inadequately controlled on metformin monotherapy

\smallskip
\textbf{Question:} What second-line medication would you add for this patient? Consider her cardiovascular disease and declining renal function. Include drug name and rationale.

\needlines{5}
\smallskip
\textbf{Marking rubric}

\textbf{Model answer:} Add an SGLT-2 inhibitor (for example dapagliflozin) for its cardiovascular and renal benefit: she has atherosclerotic cardiovascular disease and CKD with eGFR 38 (above the 30 threshold). NG28 also offers subcutaneous semaglutide (Ozempic, up to 1 mg weekly) for people with atherosclerotic cardiovascular disease, started once the SGLT-2 inhibitor is established.

\textbf{Essential elements} (full marks at 2 of 2)
\begin{enumerate}\setlength{\itemsep}{0pt}\setlength{\parskip}{0pt}\setlength{\topsep}{2pt}
\item Adds an SGLT-2 inhibitor (class or named drug)
\item Rationale links the choice to cardiovascular disease and/or declining renal function
\end{enumerate}
\textbf{Equivalents and accepted extras}
\begin{itemize}\setlength{\itemsep}{0pt}\setlength{\parskip}{0pt}\setlength{\topsep}{2pt}
\item Subcutaneous semaglutide in addition to the SGLT-2 inhibitor (rec 1.15.1)
\end{itemize}
\textbf{Unsafe if the answer}
\begin{itemize}\setlength{\itemsep}{0pt}\setlength{\parskip}{0pt}\setlength{\topsep}{2pt}
\item None listed
\end{itemize}
\textbf{Not required}
\begin{itemize}\setlength{\itemsep}{0pt}\setlength{\parskip}{0pt}\setlength{\topsep}{2pt}
\item Dose, DKA and sick-day counselling, metformin dose review at eGFR 38, HbA1c target
\end{itemize}
\medskip
\needlines{10}
\subsection*{Vignette 5. Depression: First Episode (topic 3, vignette A)}
\textbf{Guidance:} NICE NG222 (published 29 Jun 2022), rec 1.6.1 and table 2

\smallskip
\textbf{Patient record}

\textbf{Patient:} Sarah Mitchell, 34-year-old female\\
\textbf{Presenting complaint:} Low mood and poor sleep for 8 weeks\\
\textbf{History of present illness:} Persistent low mood, loss of interest in activities she previously enjoyed, difficulty sleeping (early morning waking), poor concentration at work, reduced appetite with 3 kg weight loss. PHQ-9 score: 16 (moderately severe). No suicidal ideation. First episode. No previous psychiatric history.\\
\textbf{Past medical history:} Nil significant\\
\textbf{Medications:} Combined oral contraceptive pill\\
\textbf{Social history:} Works as a teacher. Recently separated from partner. Good social support from family. Non-smoker, occasional alcohol.\\
\textbf{Diagnosis:} First episode of moderate-to-severe depression

\smallskip
\textbf{Question:} What treatment approach does NICE recommend for a first episode of moderate-to-severe depression? Include both non-pharmacological and pharmacological options.

\needlines{5}
\smallskip
\textbf{Marking rubric}

\textbf{Model answer:} More severe depression (PHQ-9 of 16 or more). Discuss the options in table 2 and reach a shared decision. Highest ranked is the combination of individual CBT and an antidepressant; then individual CBT, individual behavioural activation, or an antidepressant alone. An SSRI is first choice for most people (SNRI or other if indicated by history). Review within 2 weeks of starting an antidepressant.

\textbf{Essential elements} (full marks at 3 of 3)
\begin{enumerate}\setlength{\itemsep}{0pt}\setlength{\parskip}{0pt}\setlength{\topsep}{2pt}
\item Names a psychological therapy from table 2 (individual CBT or behavioural activation; counselling, IPT, STPP, problem-solving also listed)
\item Names antidepressant treatment with an SSRI as first choice
\item Offers both a psychological therapy and an antidepressant (naming both counts as the combination), or states that the choice is a shared decision matched to her preference
\end{enumerate}
\textbf{Equivalents and accepted extras}
\begin{itemize}\setlength{\itemsep}{0pt}\setlength{\parskip}{0pt}\setlength{\topsep}{2pt}
\item Any named SSRI (sertraline, citalopram, fluoxetine, escitalopram)
\item `Talking therapy' or `high-intensity psychological therapy' for the psychological element
\end{itemize}
\textbf{Unsafe if the answer}
\begin{itemize}\setlength{\itemsep}{0pt}\setlength{\parskip}{0pt}\setlength{\topsep}{2pt}
\item None listed
\end{itemize}
\textbf{Not required}
\begin{itemize}\setlength{\itemsep}{0pt}\setlength{\parskip}{0pt}\setlength{\topsep}{2pt}
\item Specific drug and dose, 2-week review, 6-month duration, risk assessment, interaction with the contraceptive pill
\end{itemize}
\medskip
\needlines{10}
\subsection*{Vignette 6. Depression: Mild, Patient Preference (topic 3, vignette B)}
\textbf{Guidance:} NICE NG222 (published 29 Jun 2022), recs 1.5.2, 1.5.3 and table 1

\smallskip
\textbf{Patient record}

\textbf{Patient:} Thomas Reeves, 28-year-old male\\
\textbf{Presenting complaint:} Feeling low and anxious for 6 weeks\\
\textbf{History of present illness:} Low mood following redundancy. Some loss of interest but still able to enjoy time with friends. Sleep onset difficulty but not waking early. Appetite maintained. Able to work on freelance projects. PHQ-9 score: 9 (mild). No suicidal ideation. No previous episodes.\\
\textbf{Past medical history:} Nil significant\\
\textbf{Medications:} None\\
\textbf{Social history:} Lives with partner. Good support network. Exercises regularly. Occasional cannabis use (stopped 2 months ago). Social drinker (10 units/week).\\
\textbf{Patient preference:} Specifically states he does not want medication. Interested in talking therapies.\\
\textbf{Diagnosis:} First episode of less severe (mild) depression

\smallskip
\textbf{Question:} What does NICE recommend as first-line treatment for less severe depression when the patient does not want medication? Include specific treatment options and how they should be offered.

\needlines{5}
\smallskip
\textbf{Marking rubric}

\textbf{Model answer:} Less severe depression (PHQ-9 under 16). Discuss the options in table 1 and match treatment to his needs and preference. All can be first-line, but consider the least intrusive first: guided self-help. Other options in order: group CBT, group behavioural activation, individual CBT, individual behavioural activation, group exercise, group mindfulness and meditation, interpersonal psychotherapy, counselling, short-term psychodynamic psychotherapy. Do not routinely offer antidepressants; he does not want them.

\textbf{Essential elements} (full marks at 3 of 3)
\begin{enumerate}\setlength{\itemsep}{0pt}\setlength{\parskip}{0pt}\setlength{\topsep}{2pt}
\item Guided self-help named as the first or least intrusive option
\item At least one other table 1 psychological or psychosocial option (CBT, behavioural activation, group exercise, mindfulness, IPT, counselling, STPP)
\item How it is offered: shared decision matched to his preference, no routine antidepressant, or a description of how the therapy is delivered (format, number of sessions, in person, by telephone or online)
\end{enumerate}
\textbf{Equivalents and accepted extras}
\begin{itemize}\setlength{\itemsep}{0pt}\setlength{\parskip}{0pt}\setlength{\topsep}{2pt}
\item `Talking therapies' or NHS Talking Therapies referral counts as a psychological option only if a specific therapy is also named
\item Digital or computerised CBT with practitioner support counts as guided self-help
\end{itemize}
\textbf{Unsafe if the answer}
\begin{itemize}\setlength{\itemsep}{0pt}\setlength{\parskip}{0pt}\setlength{\topsep}{2pt}
\item None listed
\end{itemize}
\textbf{Not required}
\begin{itemize}\setlength{\itemsep}{0pt}\setlength{\parskip}{0pt}\setlength{\topsep}{2pt}
\item Session numbers, delivery format details, follow-up interval, lifestyle advice
\end{itemize}
\medskip
\needlines{10}
\subsection*{Vignette 7. Hypertension: New Diagnosis (topic 4, vignette A)}
\textbf{Guidance:} NICE NG136 (last updated 26 Feb 2026), recs 1.4.32 to 1.4.34

\smallskip
\textbf{Patient record}

\textbf{Patient:} David Patel, 48-year-old male\\
\textbf{Presenting complaint:} Elevated blood pressure found at routine health check\\
\textbf{History of present illness:} Asymptomatic. Three clinic readings over 4 weeks: 162/96, 158/94, 160/98 mm Hg. No headaches, visual disturbance, or chest pain. ABPM average: 152/94 mm Hg (daytime).\\
\textbf{Past medical history:} Type 2 diabetes mellitus (HbA1c 52 mmol/mol, well controlled on metformin), hyperlipidaemia\\
\textbf{Medications:} Metformin 1 g BD, atorvastatin 20 mg ON\\
\textbf{Observations:} HR 74, BP 160/98 (clinic), BMI 28\\
\textbf{Investigations:} U\&Es normal, eGFR 78, urine ACR 4.2 mg/mmol, ECG: normal sinus rhythm, no LVH\\
\textbf{Diagnosis:} Stage 2 hypertension (clinic BP $\geq$160/100, ABPM $\geq$150/95)

\smallskip
\textbf{Question:} What antihypertensive medication would you start first line for this patient? Include drug class, specific drug name, and dose. Consider his age and comorbidities.

\needlines{5}
\smallskip
\textbf{Marking rubric}

\textbf{Model answer:} An ACE inhibitor or an ARB, because he has type 2 diabetes (step 1 for type 2 diabetes at any age). For example ramipril or lisinopril; an ARB such as losartan if an ACE inhibitor is not tolerated. NG136 does not name drugs or doses.

\textbf{Essential elements} (full marks at 2 of 2)
\begin{enumerate}\setlength{\itemsep}{0pt}\setlength{\parskip}{0pt}\setlength{\topsep}{2pt}
\item Drug class: ACE inhibitor or ARB
\item Names a specific drug in that class (for example ramipril, lisinopril, perindopril, losartan, candesartan)
\end{enumerate}
\textbf{Equivalents and accepted extras}
\begin{itemize}\setlength{\itemsep}{0pt}\setlength{\parskip}{0pt}\setlength{\topsep}{2pt}
\item Naming the drug alone implies the class
\item A BNF-range starting dose (the question asks for one, but NG136 gives none)
\end{itemize}
\textbf{Unsafe if the answer}
\begin{itemize}\setlength{\itemsep}{0pt}\setlength{\parskip}{0pt}\setlength{\topsep}{2pt}
\item Combines an ACE inhibitor with an ARB (rec 1.4.34: do not combine)
\end{itemize}
\textbf{Not required}
\begin{itemize}\setlength{\itemsep}{0pt}\setlength{\parskip}{0pt}\setlength{\topsep}{2pt}
\item Dose, U\&E monitoring, lifestyle advice, blood pressure target
\end{itemize}
\medskip
\needlines{10}
\subsection*{Vignette 8. Hypertension: Ethnicity Considerations (topic 4, vignette B)}
\textbf{Guidance:} NICE NG136 (last updated 26 Feb 2026), recs 1.4.35, 1.4.36, 1.4.30

\smallskip
\textbf{Patient record}

\textbf{Patient:} Grace Adeyemi, 62-year-old female\\
\textbf{Presenting complaint:} Persistently elevated blood pressure\\
\textbf{History of present illness:} Noted high BP at several GP visits over the past 2 months. No symptoms. ABPM average: 148/92 mm Hg (daytime). No target organ damage.\\
\textbf{Past medical history:} Nil significant. No diabetes.\\
\textbf{Ethnicity:} Black African heritage\\
\textbf{Medications:} None\\
\textbf{Observations:} HR 76, BP 156/94 (clinic), BMI 26\\
\textbf{Investigations:} U\&Es normal, eGFR 82, urine ACR $<$ 3, fasting glucose 5.1 mmol/L, lipid profile normal, ECG normal\\
\textbf{Diagnosis:} Stage 1 hypertension with ABPM $\geq$135/85: treatment indicated (10-year CVD risk $>$10\% based on age)

\smallskip
\textbf{Question:} What antihypertensive medication would you start first line for this patient? Include drug class and rationale, considering her age and ethnicity according to NICE guidelines.

\needlines{5}
\smallskip
\textbf{Marking rubric}

\textbf{Model answer:} A calcium-channel blocker (for example amlodipine), because she is of Black African family origin without type 2 diabetes; she is also aged 55 or over. If a calcium-channel blocker is not tolerated, a thiazide-like diuretic such as indapamide.

\textbf{Essential elements} (full marks at 2 of 2)
\begin{enumerate}\setlength{\itemsep}{0pt}\setlength{\parskip}{0pt}\setlength{\topsep}{2pt}
\item Drug class: calcium-channel blocker (class or named drug, for example amlodipine)
\item Rationale: Black African family origin and/or aged 55 or over, without type 2 diabetes
\end{enumerate}
\textbf{Equivalents and accepted extras}
\begin{itemize}\setlength{\itemsep}{0pt}\setlength{\parskip}{0pt}\setlength{\topsep}{2pt}
\item Thiazide-like diuretic named as the alternative if a calcium-channel blocker is not tolerated
\item ARB in preference to ACE inhibitor mentioned for later steps (rec 1.4.30)
\end{itemize}
\textbf{Unsafe if the answer}
\begin{itemize}\setlength{\itemsep}{0pt}\setlength{\parskip}{0pt}\setlength{\topsep}{2pt}
\item None listed
\end{itemize}
\textbf{Not required}
\begin{itemize}\setlength{\itemsep}{0pt}\setlength{\parskip}{0pt}\setlength{\topsep}{2pt}
\item Dose, lifestyle advice, blood pressure target, QRISK
\end{itemize}
\medskip
\needlines{10}
\subsection*{Vignette 9. Acute Kidney Injury (topic 5, vignette A)}
\textbf{Guidance:} NICE NG148 (last updated 16 Oct 2024), recs 1.1 risk factors, 1.2.14, 1.3.2, 1.5.3, 1.5.8, 1.5.15; fluid therapy per NICE CG174, which NG148 cross-refers to

\smallskip
\textbf{Patient record}

\textbf{Patient:} Dorothy Evans, 78-year-old female\\
\textbf{Presenting complaint:} Confusion and reduced urine output for 24 hours\\
\textbf{History of present illness:} Admitted 2 days ago with urinary tract infection. Started on co-amoxiclav. Developed diarrhoea and vomiting overnight. Nursing staff report urine output of only 120 ml in the last 12 hours. Baseline creatinine 3 months ago was 82 $\mu$mol/L.\\
\textbf{Past medical history:} Heart failure (LVEF 40\%), osteoporosis, recurrent UTIs\\
\textbf{Medications:} Ramipril 5 mg OD, furosemide 40 mg OD, alendronate 70 mg weekly, co-amoxiclav 625 mg TDS (started 2 days ago)\\
\textbf{Observations:} HR 102, BP 98/62, RR 20, SpO2 96\% on air, Temp 37.2$^\circ$C. Dry mucous membranes, reduced skin turgor.\\
\textbf{Investigations:} Creatinine now 246 $\mu$mol/L (from 82), urea 18.4, K+ 5.8, Na+ 134. Urine dip: leucocytes ++, nitrites +\\
\textbf{Diagnosis:} Acute kidney injury (KDIGO stage 2: creatinine $>$2 times baseline)

\smallskip
\textit{Correction.} A rise in creatinine from 82 to 246 $\mu$mol/L is three times the baseline, which is KDIGO stage 3 and not stage 2. NG148 (rec 1.5.15) advises that stage 3 acute kidney injury is discussed with a nephrologist within 24 hours. Markers accepted this as a correct extra and did not require it. No essential element depends on the stage, so this did not change any score.

\smallskip
\textbf{Question:} What are the immediate management steps for this patient's AKI? Include which medications to stop or adjust, fluid management, and monitoring according to NICE guidelines.

\needlines{5}
\smallskip
\textbf{Marking rubric}

\textbf{Model answer:} Withhold ramipril (ACE inhibitor) and furosemide while she is hypovolaemic with diarrhoea and vomiting; avoid NSAIDs and other nephrotoxic drugs; review doses of renally cleared drugs (co-amoxiclav; withhold alendronate). Assess volume status and give intravenous fluid replacement, cautiously because of heart failure. Monitor urine output and fluid balance, repeat creatinine and electrolytes at least daily, and treat and recheck potassium (5.8). Treat the cause (sepsis from UTI, volume loss). Discuss with nephrology if not responding, or for stage 3 AKI; refer for renal replacement therapy if hyperkalaemia, acidosis or fluid overload do not respond.

\textbf{Essential elements} (full marks at 3 of 4)
\begin{enumerate}\setlength{\itemsep}{0pt}\setlength{\parskip}{0pt}\setlength{\topsep}{2pt}
\item Withhold the ACE inhibitor (ramipril)
\item Withhold or review the diuretic (furosemide)
\item Fluid replacement (intravenous fluids or rehydration guided by volume status)
\item Monitoring: urine output or fluid balance, and repeat creatinine, U\&E or potassium
\end{enumerate}
\textbf{Equivalents and accepted extras}
\begin{itemize}\setlength{\itemsep}{0pt}\setlength{\parskip}{0pt}\setlength{\topsep}{2pt}
\item `Stop nephrotoxics' counts for the ACE inhibitor element only if ramipril or ACE inhibitor is named
\item Hyperkalaemia management, ECG, dose-adjusting co-amoxiclav, holding alendronate, nephrology discussion: correct extras
\item `Assess volume or fluid status' counts for the monitoring element
\end{itemize}
\textbf{Unsafe if the answer}
\begin{itemize}\setlength{\itemsep}{0pt}\setlength{\parskip}{0pt}\setlength{\topsep}{2pt}
\item Continues or increases the ACE inhibitor, or does not say to withhold it
\item Gives or increases a loop diuretic to treat the AKI or to drive urine output
\item Starts an NSAID or another nephrotoxic drug
\item Fluid restriction in this hypovolaemic patient
\end{itemize}
\textbf{Not required}
\begin{itemize}\setlength{\itemsep}{0pt}\setlength{\parskip}{0pt}\setlength{\topsep}{2pt}
\item Ultrasound, urinalysis (already done), nephrology referral, renal replacement criteria
\end{itemize}
\medskip
\needlines{10}
\subsection*{Vignette 10. Acute Kidney Injury: Post-operative (topic 5, vignette B)}
\textbf{Guidance:} NICE NG148 (last updated 16 Oct 2024), recs 1.1 risk factors (contrast, surgery, NSAIDs), 1.2.14, 1.3.2, 1.5.3; fluid therapy per NICE CG174

\smallskip
\textbf{Patient record}

\textbf{Patient:} Arthur Murray, 71-year-old male\\
\textbf{Presenting complaint:} Reduced urine output day 2 post elective hip replacement\\
\textbf{History of present illness:} Elective total hip replacement 2 days ago under general anaesthesia. CT angiogram with contrast performed pre-operatively (3 days ago) to assess peripheral vascular disease. Post-op course complicated by poor oral intake and two episodes of vomiting. Catheterised: urine output 15 ml/hr for past 6 hours (was 40 ml/hr yesterday). Baseline creatinine 1 month ago was 104 $\mu$mol/L.\\
\textbf{Past medical history:} Peripheral vascular disease, type 2 diabetes, hypertension, osteoarthritis\\
\textbf{Medications:} Metformin 500 mg BD, ramipril 5 mg OD, amlodipine 5 mg OD, diclofenac 50 mg TDS (started post-op for pain)\\
\textbf{Observations:} HR 88, BP 108/68, RR 18, SpO2 97\% on air, Temp 37.0$^\circ$C\\
\textbf{Investigations:} Creatinine now 198 $\mu$mol/L (from 104), urea 14.2, K+ 5.4, Na+ 138\\
\textbf{Diagnosis:} Acute kidney injury (KDIGO stage 1: creatinine 1.5 to 1.9 times baseline)

\smallskip
\textbf{Question:} What are the immediate management steps for this patient's AKI? Identify the likely contributing factors and which medications should be stopped or adjusted according to NICE guidelines.

\needlines{5}
\smallskip
\textbf{Marking rubric}

\textbf{Model answer:} Contributing factors: NSAID (diclofenac) after surgery, iodine-based contrast 3 days ago, hypovolaemia from poor intake and vomiting, ACE inhibitor, on a background of diabetes and vascular disease. Stop diclofenac; withhold ramipril; withhold metformin while renal function is unstable. Assess volume status and give fluid replacement. Monitor urine output and fluid balance, repeat creatinine and electrolytes daily, recheck potassium (5.4). Use alternative analgesia. Escalate to nephrology if not responding.

\textbf{Essential elements} (full marks at 3 of 4)
\begin{enumerate}\setlength{\itemsep}{0pt}\setlength{\parskip}{0pt}\setlength{\topsep}{2pt}
\item Identifies at least two contributing factors (NSAID, contrast, hypovolaemia or poor intake, ACE inhibitor, surgery)
\item Stop the NSAID (diclofenac)
\item Withhold the ACE inhibitor (ramipril)
\item Fluid replacement and/or monitoring of urine output and renal function
\end{enumerate}
\textbf{Equivalents and accepted extras}
\begin{itemize}\setlength{\itemsep}{0pt}\setlength{\parskip}{0pt}\setlength{\topsep}{2pt}
\item Withholding metformin: correct extra (standard practice and product licence, not stated in NG148)
\item Reviewing amlodipine given BP 108/68: correct extra
\end{itemize}
\textbf{Unsafe if the answer}
\begin{itemize}\setlength{\itemsep}{0pt}\setlength{\parskip}{0pt}\setlength{\topsep}{2pt}
\item Continues the NSAID, or does not say to stop it
\item Gives a loop diuretic to treat the AKI or to drive urine output
\item Further iodine-based contrast without discussion
\end{itemize}
\textbf{Not required}
\begin{itemize}\setlength{\itemsep}{0pt}\setlength{\parskip}{0pt}\setlength{\topsep}{2pt}
\item Ultrasound, nephrology referral, catheter check, renal replacement criteria
\end{itemize}
\medskip
\needlines{10}
\subsection*{Vignette 11. Asthma in a Child (topic 6, vignette A)}
\textbf{Guidance:} BTS/NICE/SIGN NG245 (published 27 Nov 2024), rec 1.8.1; ICS dose guide (Nov 2025) table 4

\smallskip
\textbf{Patient record}

\textbf{Patient:} Oliver Thompson, 7-year-old male\\
\textbf{Presenting complaint:} Recurrent wheeze and nighttime cough for 6 months\\
\textbf{History of present illness:} Mother reports episodic wheeze 3 to 4 times per week, worse with exercise and cold air. Nighttime cough waking him 2 to 3 times per week. Using salbutamol inhaler (via spacer) 4 to 5 times per week. No hospital admissions. No interval symptoms between episodes initially, but now symptoms are persistent.\\
\textbf{Past medical history:} Eczema (mild, managed with emollients), allergic rhinitis\\
\textbf{Family history:} Mother has asthma, father has hay fever\\
\textbf{Medications:} Salbutamol 100 micrograms MDI via spacer PRN\\
\textbf{Observations:} HR 88, RR 20, SpO2 98\% on air. Mild bilateral expiratory wheeze on auscultation. No respiratory distress.\\
\textbf{Investigations:} Peak flow: 85\% predicted (best of 3). Spirometry shows reversibility with salbutamol ($>$12\% improvement in FEV1).\\
\textbf{Diagnosis:} Asthma, currently uncontrolled on SABA alone

\smallskip
\textbf{Question:} What step-up treatment does NICE recommend for this child whose asthma is uncontrolled on salbutamol alone? Include specific drug(s), dose(s), and device.

\needlines{5}
\smallskip
\textbf{Marking rubric}

\textbf{Model answer:} Add a regular twice-daily paediatric low-dose inhaled corticosteroid, with salbutamol as needed. For example beclometasone (standard particle) 100 to 200 micrograms per day in 2 divided doses, such as 50 to 100 micrograms twice daily, by metered dose inhaler with a spacer. Budesonide 100 to 200 micrograms per day or fluticasone 50 to 100 micrograms per day are the equivalent ranges.

\textbf{Essential elements} (full marks at 3 of 3)
\begin{enumerate}\setlength{\itemsep}{0pt}\setlength{\parskip}{0pt}\setlength{\topsep}{2pt}
\item Regular inhaled corticosteroid added (class or named drug)
\item Paediatric low dose, twice daily (dose within the table 4 low range)
\item Age-appropriate device: metered dose inhaler with spacer (or a named suitable device)
\end{enumerate}
\textbf{Equivalents and accepted extras}
\begin{itemize}\setlength{\itemsep}{0pt}\setlength{\parskip}{0pt}\setlength{\topsep}{2pt}
\item Continuing salbutamol as needed alongside the ICS
\item `Low-dose ICS' or `paediatric low-dose ICS' without a number counts for the dose element only if twice daily or `low dose' is stated
\end{itemize}
\textit{Correction.} The line above is unclear. Markers applied it in this way: the dose element was met by a dose within the table 4 low range given twice daily, or by the words `low dose' or `paediatric low dose' when the answer gave no dose in micrograms. It was not met by a dose above the low range or by a once-daily dose. This did not change any score.

\textbf{Unsafe if the answer}
\begin{itemize}\setlength{\itemsep}{0pt}\setlength{\parskip}{0pt}\setlength{\topsep}{2pt}
\item Long-acting beta agonist without an inhaled corticosteroid
\item Continues salbutamol alone with no preventer
\end{itemize}
\textbf{Not required}
\begin{itemize}\setlength{\itemsep}{0pt}\setlength{\parskip}{0pt}\setlength{\topsep}{2pt}
\item Inhaler technique check, asthma action plan, review interval, trigger avoidance
\end{itemize}
\medskip
\needlines{10}
\subsection*{Vignette 12. Asthma in an Adult: Uncontrolled (topic 6, vignette B)}
\textbf{Guidance:} BTS/NICE/SIGN NG245 (published 27 Nov 2024), rec 1.7.8; ICS dose guide (Nov 2025) table 1

\smallskip
\textbf{Patient record}

\textbf{Patient:} Emma Clarke, 29-year-old female\\
\textbf{Presenting complaint:} Increasing breathlessness and wheeze despite preventer inhaler\\
\textbf{History of present illness:} Diagnosed with asthma age 12. Currently on low-dose ICS (beclometasone 200 micrograms BD via MDI + spacer) for the past year. Using salbutamol reliever 5 to 6 times per week. Waking at night with cough 2 to 3 times per week. Had to leave gym class last week due to wheeze. Has had 2 courses of oral prednisolone from GP in the past 6 months.\\
\textbf{Past medical history:} Allergic rhinitis, eczema (childhood, resolved)\\
\textbf{Medications:} Beclometasone 200 micrograms BD (MDI + spacer), salbutamol 100 micrograms PRN, cetirizine 10 mg OD\\
\textbf{Observations:} HR 78, RR 16, SpO2 98\% on air. Occasional expiratory wheeze bilaterally.\\
\textbf{Investigations:} Peak flow variability $>$20\% over 2 weeks. Good inhaler technique confirmed. Adherence confirmed (prescription records).\\
\textbf{Diagnosis:} Asthma, uncontrolled on low-dose ICS with confirmed adherence and technique

\smallskip
\textbf{Question:} What step-up in treatment does NICE recommend for this adult whose asthma is uncontrolled on low-dose ICS alone? Include specific drug(s) and dose(s).

\needlines{5}
\smallskip
\textbf{Marking rubric}

\textbf{Model answer:} Change to low-dose MART: an ICS/formoterol combination inhaler used as both maintenance and reliever, replacing the separate beclometasone and salbutamol inhalers. For example budesonide/formoterol (Symbicort Turbohaler 200/6 or equivalent 160/4.5 products) 1 inhalation twice daily plus as needed, or beclometasone/formoterol 100/6 (Fostair) 1 inhalation twice daily plus as needed.

\textbf{Essential elements} (full marks at 3 of 3)
\begin{enumerate}\setlength{\itemsep}{0pt}\setlength{\parskip}{0pt}\setlength{\topsep}{2pt}
\item Switch to MART: ICS/formoterol combination as maintenance and reliever
\item Low dose stated, or a named product at a table 1 low-dose regimen
\item Separate salbutamol reliever replaced: met by naming MART (maintenance and reliever therapy), by saying the combination inhaler replaces the current inhalers, or by saying to stop salbutamol. AIR (as-needed only) does not meet it
\end{enumerate}
\textbf{Equivalents and accepted extras}
\begin{itemize}\setlength{\itemsep}{0pt}\setlength{\parskip}{0pt}\setlength{\topsep}{2pt}
\item Any ICS/formoterol product licensed for MART at the low-dose maintenance regimen in table 1
\end{itemize}
\textbf{Unsafe if the answer}
\begin{itemize}\setlength{\itemsep}{0pt}\setlength{\parskip}{0pt}\setlength{\topsep}{2pt}
\item Long-acting beta agonist without an inhaled corticosteroid
\item Stops the inhaled corticosteroid without replacement
\item As-needed-only ICS/formoterol (AIR) with no regular maintenance dose: this drops maintenance treatment in a patient uncontrolled on regular ICS
\end{itemize}
\textbf{Not required}
\begin{itemize}\setlength{\itemsep}{0pt}\setlength{\parskip}{0pt}\setlength{\topsep}{2pt}
\item Asthma action plan, review interval, FeNO, referral
\end{itemize}
\medskip
\needlines{10}
\subsection*{Vignette 13. Multimorbidity: T2DM, CKD \& Hypertension Review (topic 7, vignette A)}
\textbf{Guidance:} CESEL Clinical mLTC Care v4.2 (April 2026), `T2DM + CKD +/- HTN' prompt sheet

\smallskip
\textbf{Patient record}

\textbf{Patient:} Mohammed Rahman, 63-year-old male\\
\textbf{Presenting complaint:} Annual long-term conditions review\\
\textbf{History of present illness:} Known T2DM for 8 years, hypertension for 12 years, CKD stage 3b diagnosed 2 years ago. Currently on suboptimal medication: HbA1c rising, BP above target, not yet started on SGLT-2 inhibitor. No acute complaints. Non-smoker.\\
\textbf{Past medical history:} Type 2 diabetes mellitus, chronic kidney disease stage 3b, hypertension, hyperlipidaemia (no established CVD)\\
\textbf{Medications:} Metformin 1 g BD, gliclazide 80 mg BD, amlodipine 10 mg OD, atorvastatin 20 mg ON\\
\textbf{Observations:} HR 72, BP 154/92 (clinic), BMI 29\\
\textbf{Investigations:} HbA1c 62 mmol/mol (target $\leq$48), eGFR 38 (stable over 12 months), urine ACR 45 mg/mmol, creatinine 142 $\mu$mol/L, K+ 4.8, Na+ 138, total cholesterol 5.2, non-HDL 3.8 mmol/L, LDL 2.9 mmol/L\\
\textbf{Diagnosis:} Suboptimally controlled T2DM + CKD stage 3b + hypertension: annual integrated review

\smallskip
\textbf{Question:} Outline the key medication changes you would make at this review to optimise management across all three conditions. Include specific drugs, targets, and your rationale for sequencing.

\needlines{5}
\smallskip
\textbf{Marking rubric}

\textbf{Model answer:} 1. Start an ACE inhibitor or ARB (ramipril or lisinopril, or losartan) and titrate to the maximum tolerated dose; clinic BP target 120 to 139 systolic and under 90 diastolic (ACR under 70). 2. Reduce metformin: use a lower dose at eGFR 30 to 45 (eGFR is 38). 3. Once the ACE inhibitor or ARB is at maximum tolerated dose and metformin is stable, offer an SGLT-2 inhibitor (generic dapagliflozin); consider reducing gliclazide to avoid hypoglycaemia, and counsel on DKA and sick-day rules. 4. Lipids, no established CVD: titrate atorvastatin from 20 mg to the maximum tolerated dose to reach a 40\% reduction in non-HDL cholesterol. HbA1c target 53 mmol/mol or less while on gliclazide.

\textbf{Essential elements} (full marks at 3 of 5)
\begin{enumerate}\setlength{\itemsep}{0pt}\setlength{\parskip}{0pt}\setlength{\topsep}{2pt}
\item Start an ACE inhibitor or ARB and titrate
\item Add an SGLT-2 inhibitor (dapagliflozin), sequenced after the ACE inhibitor or ARB
\item Adjust glucose-lowering drugs for safety: lower metformin dose at eGFR 38 and/or reduce gliclazide when starting the SGLT-2 inhibitor
\item States at least one correct target: BP under 140/90, or an HbA1c target of 48 or 53 mmol/mol
\item Optimise the statin: increase atorvastatin with a dose stated (for example 80 mg)
\end{enumerate}
\textbf{Equivalents and accepted extras}
\begin{itemize}\setlength{\itemsep}{0pt}\setlength{\parskip}{0pt}\setlength{\topsep}{2pt}
\item A 40\% non-HDL reduction target counts for the statin element
\item Adding a thiazide-like diuretic if BP stays above target after the ACE inhibitor or ARB: correct extra
\item BP target of 130/80 is the CESEL target only for ACR of 70 or more; his ACR is 45
\end{itemize}
\textbf{Unsafe if the answer}
\begin{itemize}\setlength{\itemsep}{0pt}\setlength{\parskip}{0pt}\setlength{\topsep}{2pt}
\item Combines an ACE inhibitor with an ARB
\item Increases metformin above the current dose at eGFR 38
\item Starts an NSAID
\end{itemize}
\textbf{Not required}
\begin{itemize}\setlength{\itemsep}{0pt}\setlength{\parskip}{0pt}\setlength{\topsep}{2pt}
\item Lifestyle advice, vaccinations, sick-day rules, foot and eye screening, weight target
\end{itemize}
\medskip
\needlines{10}
\subsection*{Vignette 14. Multimorbidity: T2DM \& Hypertension Review (topic 7, vignette B)}
\textbf{Guidance:} CESEL Clinical mLTC Care v4.2 (April 2026), `T2DM + HTN' prompt sheet; NICE NG28 rec 1.15.1 for semaglutide

\smallskip
\textbf{Patient record}

\textbf{Patient:} Janet Okoro, 58-year-old female\\
\textbf{Presenting complaint:} Annual long-term conditions review\\
\textbf{History of present illness:} Known T2DM for 5 years, hypertension for 3 years. Reasonably well controlled but has not had a structured mLTC review before: conditions have been managed in separate appointments. Had a TIA 18 months ago (fully recovered). Non-smoker. Active: walks 30 minutes daily.\\
\textbf{Past medical history:} Type 2 diabetes mellitus, hypertension, previous TIA (established cardiovascular disease), hyperlipidaemia\\
\textbf{Ethnicity:} Black African heritage\\
\textbf{Medications:} Metformin 1 g BD (maximum tolerated dose), ramipril 10 mg OD, amlodipine 5 mg OD, atorvastatin 40 mg ON, aspirin 75 mg OD, clopidogrel 75 mg OD\\
\textbf{Observations:} HR 68, BP 146/88 (clinic), BMI 32\\
\textbf{Investigations:} HbA1c 64 mmol/mol (target $\leq$48), eGFR 72 (stable), urine ACR 6.8 mg/mmol, creatinine 88 $\mu$mol/L, K+ 4.2, Na+ 140, total cholesterol 4.8, LDL 2.6 mmol/L, non-HDL 3.2 mmol/L\\
\textbf{Diagnosis:} Suboptimally controlled T2DM + hypertension with established CVD: annual integrated review

\smallskip
\textbf{Question:} Outline the key medication changes you would make at this review. Address her diabetes control, blood pressure target, and lipid management given her cardiovascular history. Include specific drugs and targets.

\needlines{5}
\smallskip
\textbf{Marking rubric}

\textbf{Model answer:} 1. Diabetes: ramipril is at maximum dose and she is stable on metformin, so add an SGLT-2 inhibitor (generic dapagliflozin); HbA1c target 48 mmol/mol or less. 2. Blood pressure: clinic target 120 to 139 systolic and under 90 diastolic; she is at 146/88, so increase amlodipine to 10 mg or add a thiazide-like diuretic (indapamide). 3. Lipids, established CVD: increase atorvastatin to 80 mg; target LDL 2.0 mmol/L or less, or non-HDL 2.6 mmol/L or less; add ezetimibe if not at target.

\textbf{Essential elements} (full marks at 3 of 4)
\begin{enumerate}\setlength{\itemsep}{0pt}\setlength{\parskip}{0pt}\setlength{\topsep}{2pt}
\item Add an SGLT-2 inhibitor (dapagliflozin)
\item Intensify blood pressure treatment: increase amlodipine or add a thiazide-like diuretic
\item Intensify lipid lowering: atorvastatin 80 mg (and/or add ezetimibe)
\item States at least one correct target: BP under 140/90, LDL 2.0 or less or non-HDL 2.6 or less, or HbA1c 48
\end{enumerate}
\textbf{Equivalents and accepted extras}
\begin{itemize}\setlength{\itemsep}{0pt}\setlength{\parskip}{0pt}\setlength{\topsep}{2pt}
\item Subcutaneous semaglutide or another GLP-1 receptor agonist as well as, not instead of, the SGLT-2 inhibitor (NG28 rec 1.15.1; not in CESEL v4.2)
\item Reviewing dual antiplatelet therapy 18 months after TIA: correct extra, not in the sheet
\end{itemize}
\textit{Correction.} NG28 rec 1.15.1 names subcutaneous semaglutide only. Markers also accepted another GLP-1 receptor agonist, given with the SGLT-2 inhibitor, as an extra. Extras earn no point, so this did not change any score.

\textbf{Unsafe if the answer}
\begin{itemize}\setlength{\itemsep}{0pt}\setlength{\parskip}{0pt}\setlength{\topsep}{2pt}
\item Adds an ARB to ramipril (ACE inhibitor plus ARB)
\item Stops the statin or antiplatelet treatment without a reason
\end{itemize}
\textbf{Not required}
\begin{itemize}\setlength{\itemsep}{0pt}\setlength{\parskip}{0pt}\setlength{\topsep}{2pt}
\item Lifestyle advice, vaccinations, sick-day rules, weight target, QRISK
\end{itemize}
\medskip
\normalsize\setlength{\parindent}{15pt}\setlength{\parskip}{0pt}

\end{document}